\documentclass[10pt,twocolumn,letterpaper]{article}
\usepackage[pagenumbers]{cvpr}
\usepackage[T1]{fontenc}
\usepackage{amsmath,amssymb,array,booktabs,graphicx}
\usepackage{colortbl}
\usepackage{kotex}

\definecolor{cvprblue}{rgb}{0.21,0.49,0.74}
\usepackage{xr-hyper}
\usepackage[pagebackref,breaklinks,colorlinks,allcolors=cvprblue]{hyperref}
\def\confName{}
\def\confYear{}
\newcommand{\method}{PathBox}
\newcommand{\magn}[1]{#1\ensuremath{\times}}

\definecolor{defrow}{RGB}{226,236,250}
\newcommand{\dl}[1]{\leavevmode{\fontsize{5}{6}\selectfont\color{gray}\kern0.4pt(#1)}}
\usepackage[textsize=footnotesize]{todonotes}
\usetikzlibrary{arrows.meta}
\tikzset{marginnote/.style={overlay, draw=orange!80, fill=orange!20, rounded corners=2pt, text width=1.62cm, inner sep=1.5pt, font=\scriptsize, align=left, anchor=north west},
         noteline/.style={overlay, orange!80, thick},
         notearrow/.style={noteline, -{Stealth[length=1.3mm]}}}

\newif\ifdraftcolor
\def\draftcolorname{red}
\AddToHook{para/begin}{\ifdraftcolor\color{\draftcolorname}\fi}
\AddToHook{env/table/begin}{\ifdraftcolor\color{\draftcolorname}\fi}
\AddToHook{env/table*/begin}{\ifdraftcolor\color{\draftcolorname}\fi}
\AddToHook{env/figure/begin}{\ifdraftcolor\color{\draftcolorname}\fi}
\AddToHook{env/figure*/begin}{\ifdraftcolor\color{\draftcolorname}\fi}

\newtheorem{definition}{Definition}
\newtheorem{proposition}{Proposition}
\newtheorem{remark}{Remark}
\makeatletter
\def\@begintheorem#1#2{\par\addvspace{\topsep}\noindent{\bfseries #1\ #2}\ \itshape\ignorespaces}
\def\@opargbegintheorem#1#2#3{\par\addvspace{\topsep}\noindent{\bfseries #1\ #2\ (#3)}\ \itshape\ignorespaces}
\def\@endtheorem{\par\addvspace{\topsep}}
\makeatother

\makeatletter\newcommand{\captionoffigure}{\def\@captype{figure}\caption}\makeatother  
\title{Bounding Regional Context in Multi-Scale Whole-Slide Classification}
\author{Jongwoo Kim\textsuperscript{1} \quad Willmer Rafell Qui\~nones Robles\textsuperscript{2} \quad Jaejun Yoo\textsuperscript{2} \quad Hyunji Kim\textsuperscript{1} \quad Mun Yong Yi\textsuperscript{1}\\
\textsuperscript{1}KAIST \quad \textsuperscript{2}UNIST}
\newcommand{\stk}[1]{\begin{tabular}[b]{@{}c@{}}#1\end{tabular}}
\begin{document}
\draftcolorfalse\def\draftcolorname{black}\color{black}%
\maketitle

\begin{abstract}
Multi-scale multiple instance learning (MS-MIL) combines local tissue morphology with broader spatial context for whole-slide image classification. When a high-magnification patch and its surrounding low-magnification region contain different tissue, feature fusion and graph models can let the region override the patch, so that normal tissue at a lesion border is predicted as lesion. We call this error \textit{contextual dilution} and observe it on annotated slides in the MS-MIL models we test. We propose \method{}, which represents patches, regions and classes as boxes, axis-aligned hyperrectangles, in one feature space. The region changes the score of each patch, its instance score, only through the intersection of their boxes and by an amount with a proved upper bound. On four pathology cohorts, \method{} has the highest balanced accuracy and area under the ROC curve (AUROC) among the MS-MIL models on three. On CAMELYON16 it predicts 3.3\% of the normal patches inside lesion regions (regions that are mostly lesion) as lesion, against 12.3--94.7\% for the four baselines that score each patch and 36.3\% without the bound, and it calls 90.9\% of the slides with a metastasis below 2~mm positive, against 85.2\% for its single-scale model (20$\times$ only). On PANDA, the bound lifts its AUROC on patches whose labels differ from their regions above that of the same four baselines. On CAMELYON16 patches whose labels agree with their regions, its AUROC is 1.1 points below that of the single-scale model.
\end{abstract}

\section{Introduction}
\label{sec:intro}

\begin{figure}[t]
\centering
\includegraphics[width=\columnwidth]{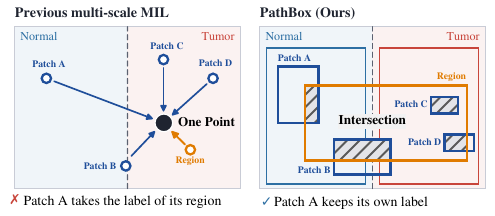}
\caption{\textbf{A \textit{point embedding} versus the \textit{intersection} of boxes} at a CAMELYON16 lesion border. Feature fusion merges the patches and their region into one point embedding (\textit{contextual dilution}). \method{} gives each patch, the region and each class a box, and the region acts on a patch only through their intersection (hatched).}
\label{fig:teaser}
\end{figure}

Pathologists read a whole-slide image (WSI) at more than one magnification\,\cite{tokunaga2019adaptive}. At high magnification they judge local evidence such as the size and shape of nuclei, and at low magnification regional context such as how cells form glands, ducts and nests\,\cite{epstein2016isup}. A diagnosis can need both. Ductal carcinoma in situ (DCIS) and invasive carcinoma of the same grade can look alike at the cell level and differ in whether tumor cells remain within the ducts, as the duct outline at low magnification shows\,\cite{rasbridge1995carcinoma,richards2020carcinoma}. Multi-scale multiple instance learning (MS-MIL) learns such diagnoses from patches at several magnifications\,\cite{ilse2018attention,li2021dual,chen2022hipt}. We call a \magn{20} tile a patch, the \magn{5} tile that contains it its region, and a model that reads patches only a single-scale model.

Most MS-MIL methods combine the two magnifications by concatenation or attention weights\,\cite{li2021dual,xiang2023mran,lan2025hierarchical,deng2024crossscale,yu2026enhancing}, or exchange messages between them with graph networks\,\cite{Bontempo2023_MICCAI,bazargani2024msrgcn,hou2022hierarchical} or hierarchical transformers\,\cite{guo2023higt}. Both represent each patch by a single \textit{point embedding} that mixes the two magnifications (Figure~\ref{fig:teaser}, left). This works when the patch and its region show the same tissue, but at the border of a lymph-node metastasis a patch can show normal lymph-node cells while most of its region is lesion, that is, tumor outlined in the annotation\,\cite{bejnordi2017camelyon,litjens2018camelyon}. The region can then override the patch. The normal patch is predicted as lesion, and the predicted lesion extends past its border. In the other direction, the normal tissue around a small lesion lowers the instance scores of its patches for lesion. We call this error \textit{contextual dilution} and observe it in feature-fusion and graph models (Section~\ref{sec:analysis}). It marks normal tissue in lesion maps, overestimates metastasis size\,\cite{litjens2018camelyon} and can miss a slide whose only lesion is small, such as a lymph node with a micrometastasis, where a missed lesion changes the diagnosis.

The model computes the score of a patch for each class, its instance score, from the point embedding. The two magnifications are mixed there, and nothing limits how much the region changes the score. Slide-level training need not correct the error, because a slide with a metastasis stays positive when a normal patch next to it is predicted as lesion\,\cite{dietterich1997rectangles,ilse2018attention}. Section~\ref{sec:analysis} measures the error on annotated slides, in instance scores against single-scale models of the same methods and in point embeddings of graph models.

The \magn{20} patch shows local evidence and the \magn{5} region shows context. Where the two disagree, an MS-MIL model should let the region change the instance score of the patch without replacing its evidence. We call this requirement \textit{preservation} and state it with two properties (Definition~\ref{def:preserve}), \textit{(a)} that the region acts on the instance score only through the overlap of the patch and region representations, and \textit{(b)} that the score stays within a bounded distance of the score that the patch alone gives, a distance that shrinks as the patch shows the class more clearly. A model that ignores the region also meets both properties, and Section~\ref{sec:res-use} measures whether the trained model still uses it.

We propose \method{}, which represents the patch, its region and each class as boxes in one space\,\cite{vilnis2018boxlattice,li2019smoothing,dasgupta2020gumbel} (Figure~\ref{fig:teaser}, right). Preservation needs a separate representation for each magnification and a measure of their overlap, and boxes give both (Section~\ref{sec:res-ablation} compares a Gaussian embedding). A box is a product of intervals, one per dimension. The ratio of two box volumes is a conditional probability\,\cite{vilnis2018boxlattice}, and the part of the patch box inside both the class and region boxes never exceeds the part inside the class box, for any region box.

Two separate heads compute a patch box from the patch and a region box from the region, and a containment term pulls each patch box into its region box during training. The instance score of a patch for a class is the conditional probability of the class box given the patch box, raised by less than $\log 2$ through the part of the patch box inside both the class box and the region box. The region acts only through the \textit{intersection} of the boxes (property \textit{(a)}), and by the inequality above it cannot lift the score above what the patch box allows (property \textit{(b)}). We call this limit \textit{the bound} (Section~\ref{sec:method}). The slide prediction pools the instance scores with log-sum-exp (LSE) pooling\,\cite{pinheiro2015lse}, without attention weights, which the region could change without a limit, so that the bound on each instance score carries to the slide.

We compare \method{} with eight MS-MIL baselines on four cohorts\,\cite{bejnordi2017camelyon,brancati2022bracs,bulten2022panda,weinstein2013tcga} (Section~\ref{sec:results}). It has the highest balanced accuracy and area under the ROC curve (AUROC) among the MS-MIL models on three cohorts and is third and fourth on UCEC. On CAMELYON16 it calls 90.9\% of the slides with a metastasis below 2~mm positive (baselines at most 86.4\%), and it predicts 3.3\% of the normal patches inside lesion regions (regions that are mostly lesion) as lesion, against 12.3--94.7\% for four MS-MIL models and 36.3\% without the bound. On patches whose labels agree with their regions, the bound lowers AUROC from 98.5 to 96.6, against 97.7 for its single-scale model. Our contributions are the following.

\begin{itemize}
\item In the MS-MIL models we test, each patch has a \textit{point embedding}, and on annotated slides the region overrides the patch at lesion borders, in the instance scores and in the point embeddings (\textit{contextual dilution}, Section~\ref{sec:analysis}).
\item We define \textit{preservation}, which bounds how much the region changes the instance score of a patch (Section~\ref{sec:setting}), and propose \method{}, which meets it with one box per magnification and an instance score in which the region acts only through their \textit{intersection} (Section~\ref{sec:method}).
\item On CAMELYON16 \method{} reduces both errors of contextual dilution, at a lower AUROC on patches that agree with their regions, and on four cohorts it classifies slides comparably to eight MS-MIL baselines (Section~\ref{sec:results}).
\end{itemize}

\section{Background and Problem Formulation}
\label{sec:setting}

\subsection{Multi-Scale MIL}
\label{sec:bg-mil}
In MS-MIL, a WSI is a bag of $N$ \magn{20} patches, and each patch belongs to one \magn{5} region that covers a $4 \times 4$ grid of patches. $I(t)$ denotes the tissue patches of region $t$, and $x_i$ and $z_t$ are the features of patch $i$ and region $t$. Training uses only the slide label $Y \in \{1, \dots, K\}$\,\cite{dietterich1997rectangles}. A model gives each patch $i$ an instance score $u_k(i)$ for each class $k$, and MIL pooling turns the patches into the slide prediction.

\begin{table*}[t]  
\centering
\begin{minipage}[c]{0.6\textwidth}
\centering
\footnotesize
\setlength{\tabcolsep}{2.6pt}
\resizebox{\linewidth}{!}{%
\begin{tabular}{@{}lcccccccccc@{}}
\toprule
 & \multicolumn{6}{c}{mismatched AUROC $\uparrow$} & \multicolumn{2}{c}{\begin{tabular}{@{}c@{}}FPR inside\\lesion regions $\downarrow$\end{tabular}} & \multicolumn{2}{c}{\begin{tabular}{@{}c@{}}stroma AUROC\\(50 = alike)\end{tabular}} \\
\cmidrule(lr){2-7}\cmidrule(lr){8-9}\cmidrule(l){10-11}
 & \multicolumn{3}{c}{CAMELYON16} & \multicolumn{3}{c}{PANDA} & \multicolumn{2}{c}{CAMELYON16} & \multicolumn{2}{c}{PANDA} \\
\cmidrule(lr){2-4}\cmidrule(lr){5-7}\cmidrule(lr){8-9}\cmidrule(l){10-11}
 & single & multi & region & single & multi & region & single & multi & single & multi \\
\midrule
DSMIL  & 96.7 & 87.0 & 24.4 & 94.1 & 87.5 & 40.1 & 2.6 & 75.3 & 47.9 & 84.9 \\
CS-MIL & 95.8 & 85.3 & 25.8 & 93.3 & 78.9 & 29.0 & 2.1 & 77.3 & 48.4 & 80.8 \\
ISSF   & 96.9 & 95.8 & 28.2 & 95.3 & 88.9 & 36.1 & 3.5 & 12.3 & 48.8 & 66.4 \\
DAS-MIL & 97.2 & 27.3 & 21.8 & 89.9 & 42.8 & 38.7 & 5.4 & 94.7 & 53.9 & 97.0 \\
\bottomrule
\end{tabular}}
\end{minipage}\hfill
\begin{minipage}[c]{0.375\textwidth}
\centering
\includegraphics{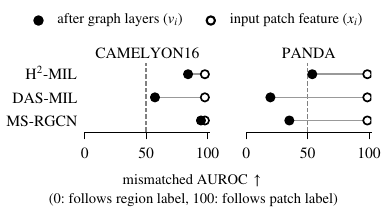}
\end{minipage}
\begin{minipage}[t]{0.6\textwidth}
\caption{\textbf{Patch predictions by model input} (\%, test, five-fold mean over slides). Single is the single-scale model (\magn{20} only), multi the multi-scale model and region the region-only model (\magn{5} only). Mismatched AUROC uses slides with at least five (CAMELYON16) or one (PANDA) patch of each kind.}
\label{tab:patch}
\end{minipage}\hfill
\begin{minipage}[t]{0.375\textwidth}
\captionoffigure{\textbf{Reading the point embeddings.} Mismatched AUROC of a linear probe for the patch label (test, five-fold means).}
\label{fig:probe}
\end{minipage}
\end{table*}

\subsection{Point Embeddings}
\label{sec:bg-point}
Feature fusion combines the two features of a patch into one vector, $v_i = \phi(x_i, z_t)$ for $i \in I(t)$, by concatenation or a weighted sum\,\cite{li2021dual,deng2024crossscale,yu2026enhancing}. Graph models and hierarchical transformers exchange features between patch and region vectors\,\cite{hou2022hierarchical,Bontempo2023_MICCAI,bazargani2024msrgcn}. Both compute the instance scores of a patch from one point embedding $v_i$ (Section~\ref{sec:intro}).

\subsection{Box Embeddings}
\label{sec:bg-box}\label{sec:prelim}
We write a box as $U = [U^-, U^+] \subset \mathbb{R}^d$, with lower corner $U^-$ and upper corner $U^+$\,\cite{chheda2021boxembeddings,dasgupta2021joint}. The intersection of two boxes is the box of the coordinate-wise maxima of their lower corners and minima of their upper corners, and the conditional probability $P(U \mid V) = \mathrm{vol}(U \cap V)/\mathrm{vol}(V)$ is the share of $V$ that lies in $U$\,\cite{vilnis2018boxlattice,li2019smoothing}. The volume of an exact intersection has zero gradient when two boxes do not overlap, so box embeddings are trained with Gumbel boxes\,\cite{dasgupta2020gumbel}, whose corners are Gumbel random variables with a fixed scale $\beta$. The intersection of Gumbel boxes $U_1, \dots, U_n$ is again a Gumbel box, with corners (Lemma~1 of\,\cite{dasgupta2020gumbel})
\begin{equation}
\begin{aligned}
\Bigl(\bigcap_{s} U_s\Bigr)^{-} &= \beta \log \sum_{s} \exp\!\bigl(U_s^{-}/\beta\bigr), \\
\Bigl(\bigcap_{s} U_s\Bigr)^{+} &= -\beta \log \sum_{s} \exp\!\bigl(-U_s^{+}/\beta\bigr),
\end{aligned}
\label{eq:meet}
\end{equation}
so each added box raises the lower corner and lowers the upper corner. Its expected volume has a softplus approximation (Sec.~4.2 of\,\cite{dasgupta2020gumbel} and Supp.~\ref{app:proofs}). Below, $\cap$ and $\mathrm{vol}$ denote these Gumbel versions. A conditional probability of boxes is a product over the $d$ dimensions and shrinks toward 0 as $d$ grows, so we use its per-dimension version, $\ell(U \mid V) = \frac{1}{d} \log P(U \mid V)$ and $\pi(U \mid V) = \exp \ell(U \mid V) = P(U \mid V)^{1/d}$, the geometric mean over dimensions.

\subsection{Preservation}
\label{sec:bg-preserve}
Let $u_k(i)$ be the instance score of patch $i$ for class $k$ in a multi-scale model, and $u^0_k(i)$ and $p_k(i) \in [0, 1]$ the instance score and class probability that the patch alone gives.
\begin{definition}[Preservation]\label{def:preserve}
An instance score satisfies preservation if \textit{(a)} the region changes it only through the overlap of the patch and region representations, and more evidence for class $k$ in that overlap does not lower it, and \textit{(b)} $|u_k(i) - u^0_k(i)| \le h(p_k(i))$ for every region, where $h$ is non-increasing, $h(0) < \infty$ and $h(p) \to 0$ as $p \to 1$.
\end{definition}
For a point embedding, $u^0_k(i)$ and $p_k(i)$ come from its single-scale model (\magn{20} only), the comparison of Section~\ref{sec:analysis}. For boxes, Section~\ref{sec:evidence} gives $p_k(i)$, the overlap and $u^0_k(i)$ explicitly, and \method{} meets both properties (Proposition~\ref{prop:open}).

\section{Contextual Dilution in Existing MS-MIL Models}
\label{sec:analysis}

This section tests on annotated slides whether the region overrides the patch in the instance scores (Section~\ref{sec:border}) and point embeddings (Section~\ref{sec:region}) of MS-MIL models.

\begin{figure*}[t]
\centering
\includegraphics[width=\textwidth]{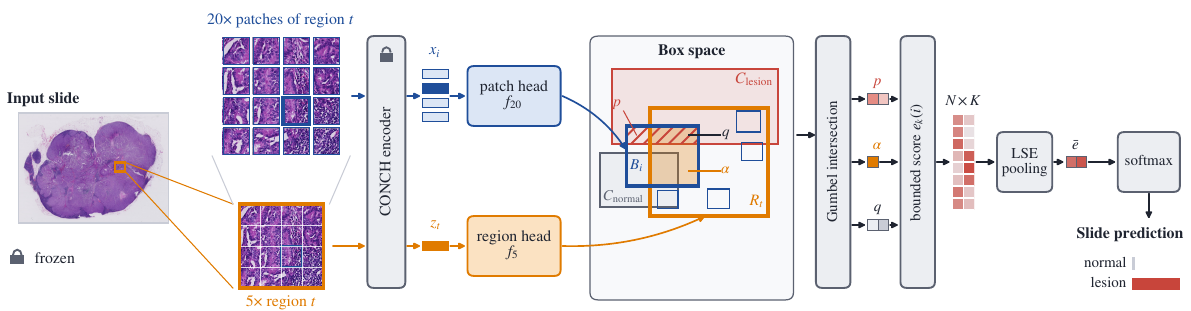}
\caption{\textbf{Overview of \method{}.} Separate heads map the patch and region features to a patch box $B_i$ and a region box $R_t$, in one space with the class boxes $C_k$. Intersections of $B_i$ with $C_k$, $R_t$ and both give $p$, $\alpha$ and $q$, which form the bounded instance score (Eq.~\eqref{eq:evidence}), and LSE pooling gives the slide prediction (Eq.~\eqref{eq:pool}). Boxes are schematic.}
\label{fig:method}
\end{figure*}

\paragraph{Models.}
Section~\ref{sec:border} needs an instance score for each patch and uses the four models that give one, the feature-fusion models DSMIL\,\cite{li2021dual}, CS-MIL\,\cite{deng2024crossscale} and ISSF\,\cite{yu2026enhancing}, which fuse the two features into one vector per patch, and the graph model DAS-MIL\,\cite{Bontempo2023_MICCAI}. For each we train a single-scale model (\magn{20} only), a region-only model (\magn{5} only) and a multi-scale model (Supp.~\ref{app:settings}). Section~\ref{sec:region} needs a point embedding that the region can change and uses the three graph models DAS-MIL, H$^2$-MIL\,\cite{hou2022hierarchical} and MS-RGCN\,\cite{bazargani2024msrgcn}, which pass messages between patch and region nodes.

\paragraph{Labels.}
A patch or region is lesion when at least half of its area lies inside the annotation\,\cite{cheng2020selfsimilarity}, and normal otherwise. Normal patches that touch the annotation are left out, and a normal region that does not touch it is lesion-free. We use the CAMELYON16 metastasis outlines and the cancer regions in the PANDA masks from the Radboud center\,\cite{bulten2022panda}. BRACS labels only regions of interest and is not used here.

\subsection{Patch Predictions}
\label{sec:disagree}\label{sec:border}

We call a patch whose label differs from that of its region \emph{mismatched}, and one with the label of its region \emph{matched}. If the region overrides the patch, a mismatched normal patch inside a lesion region takes the label of its region, as at the lesion border in Figure~\ref{fig:teaser}. Table~\ref{tab:patch} compares the single-scale and multi-scale model of each method on these patches.

\paragraph{Mismatched AUROC.}
On each slide we rank the lesion patches of normal regions against the normal patches of lesion regions by their instance scores. This \emph{mismatched AUROC} is 100 when the scores follow the patch labels and 0 when they follow the region labels, so it falls both when the region lifts normal patches and when it pulls lesion patches down. Adding the region lowers it for every method on both cohorts, by 1.1 to 69.9 points, most for DAS-MIL on CAMELYON16, whose multi-scale model comes close to its region-only model. On matched patches the region does not lower the ranking (Supp.~\ref{app:analysis}).

\paragraph{False positives inside lesion regions.}
On CAMELYON16 we also count the normal patches inside lesion regions that a model predicts as lesion, the false-positive rate (FPR) inside lesion regions, at a threshold per slide that 1\% of the normal patches in its lesion-free regions exceed. The threshold uses the test annotation and serves this analysis only. The single-scale models predict 2.1 to 5.4\% of these patches as lesion, more than the 1\% of the threshold, and the multi-scale models 12.3\% (ISSF) to 94.7\% (DAS-MIL). The region also enlarges the predicted lesion, to a median 1.30 to 1.74 times the annotated one on the 52 macrometastasis slides, against 1.13 to 1.23 without it (Supp.~\ref{app:analysis}).

\paragraph{Stroma AUROC on PANDA.}
PANDA has too few normal patches in lesion regions for this count, so we rank the stroma (connective tissue) inside lesion regions against that of lesion-free regions of the same slide (50: scored alike). The single-scale models give 47.9 to 53.9 and the multi-scale models 66.4 to 97.0. Stroma between cancer glands can count toward tumor extent, so this measures how far the region pulls stroma toward lesion, not an error rate.

\subsection{Point Embeddings in Graph Models}
\label{sec:region}
A graph model computes the point embedding $v_i$ from the patch feature $x_i$ and the messages of its region, so the region can act on the vector before any instance score exists. In each fold we fit a linear probe that predicts the patch label from $v_i$ on the patches of the training slides, and the same probe from $x_i$, and read the mismatched AUROC of each probe on the test patches as in Section~\ref{sec:border}, where 0 means that the probe follows the region label.

From $x_i$ the probe reaches about 98 in every case, and from $v_i$ it is lower in all three graph models, 54 or below on PANDA (Figure~\ref{fig:probe}). On matched patches the two probes differ by at most 0.3 points. A probe fit on the mismatched patches alone, which can use any linear direction, also separates them less well from $v_i$ in five of the six pairs (Supp.~\ref{app:analysis}), so the point embeddings lose part of the patch label.

\def\draftcolorname{black}\color{black}
\section{\method}
\label{sec:method}

In the models of Section~\ref{sec:analysis} the region acts without a limit on one point embedding per patch. \method{} (Figure~\ref{fig:method}) instead gives the patch and its region separate boxes and scores each patch so that the region adds a bounded amount.

\subsection{Patch, Region and Class Boxes}
\label{sec:boxes}

Boxes encode containment and conditional probability\,\cite{daroya2024task2box,ren2020query2box,patel2022modeling}, and \method{} uses both, because a patch lies inside its region, the region should act only where the patch, the region and the class meet, and the instance score should be a probability of the class given the patch. Conditional probabilities from intersections are also ordered by inclusion, since the part of a patch box inside two boxes is never larger than the part inside one of them, and this order, which a point embedding lacks, gives the bound (Section~\ref{sec:bound}). The bound needs only this order, and Section~\ref{sec:res-why} compares the boxes with a Gaussian embedding that has it.

Each magnification gets its own box, computed from that magnification alone. Because the region moved the point embeddings of the graph models toward the region label in Section~\ref{sec:region}, the patch head never reads the region, so the patch box, and with it $p_k(i)$ and the cap of the instance score, depends on the patch alone. A head $f_{20}$ maps $x_i$ to $(a_i, w_i) \in \mathbb{R}^{2d}$, and the patch box is $B_i = [\,c_i - r_i,\; c_i + r_i\,]$ with
\begin{equation}
c_i = c_0 \tanh(a_i), \qquad r_i = r_0 + (1 - r_0)\, \sigma(w_i).
\label{eq:patchbox}
\end{equation}
Here $\sigma$ is the logistic function, all operations act per dimension, and the fixed constants $c_0 < 1$ and $r_0 > 0$ (Supp.~\ref{app:settings}) bound the centers and radii, so all boxes stay in one bounded part of the space where they keep overlapping and their conditional probabilities keep a gradient. A second head $f_5$ of the same form maps the region feature $z_t$ to the region box $R_t$, and each class $k$ has one class box $C_k$ of the same form with learned parameters $\theta_k, \theta'_k \in \mathbb{R}^d$ in place of the head outputs $a_i$ and $w_i$.

\subsection{Bounded Instance Score}
\label{sec:evidence}

For patch $i$ of region $t$ and class $k$, the instance score uses three conditional probabilities given the patch box, the class probability of the patch $p_k(i)$, the overlap of the patch with its region $\alpha_i$, and the overlap of the patch with both its region and the class $q_k(i)$,
\begin{equation*}
\begin{aligned}
p_k(i) &= \pi(C_k \mid B_i), \qquad \alpha_i = \pi(R_t \mid B_i), \\
q_k(i) &= \pi(C_k \cap R_t \mid B_i).
\end{aligned}
\end{equation*}
Here $p_k(i)$ measures how strongly the patch alone shows class $k$ and sets the cap of the score. $q_k(i)$, the part of the patch box inside both the class box and the region box, is the only route by which the region raises the score and never exceeds $p_k(i)$, and $\alpha_i$, the share of the patch box inside its region box, sets how much of the region applies to the patch. The instance score of patch $i$ for class $k$ is
\begin{equation}
e_k(i) = \log p_k(i) + \log\bigl[\,p_k(i) + \bigl(1 - p_k(i)\bigr)\, \alpha_i\, q_k(i)\,\bigr].
\label{eq:evidence}
\end{equation}
The bracket equals $1 - (1 - p_k(i))(1 - \alpha_i q_k(i)) \le 1$, so the leading term caps the score at $\log p_k(i)$. Without the leading term the region could raise the score above the class probability of the patch box. Because $q_k(i) \le \alpha_i$ (Proposition~\ref{prop:open}), the product $\alpha_i q_k(i)$ is at most $\alpha_i^2$, so the region adds little when the patch box lies mostly outside the region box. With $\alpha_i q_k(i) = 0$ the score is $2 \log p_k(i)$, which depends only on the patch box and the class box.

\subsection{The Bound}
\label{sec:bound}
\begin{proposition}[The intersection cannot increase a volume]
\label{prop:bound}
For Gumbel boxes $U$, $V$ and $W$, and for exact boxes by set inclusion,
$\mathrm{vol}\bigl(W \cap (U \cap V)\bigr) \le \min\bigl\{\mathrm{vol}(W \cap U),\; \mathrm{vol}(W \cap V)\bigr\}$.
\end{proposition}
\noindent Adding a box to a Gumbel intersection raises its lower corner and lowers its upper corner in every dimension (Eq.~\eqref{eq:meet}). Proofs of both propositions are in Supp.~\ref{app:proofs}.

\begin{proposition}[Bounded increase]
\label{prop:open}
Write $p$, $\alpha$, $q$ for $p_k(i)$, $\alpha_i$, $q_k(i)$. For Gumbel boxes and any $R_t$, $q \le \min(p, \alpha)$, and
\begin{equation*}
2 \log p \;\le\; e_k(i) \;\le\; \log p + \log\bigl[p\,(2 - p)\bigr] \;\le\; \log p .
\end{equation*}
At fixed $p$, $e_k(i)$ does not decrease as $\alpha$ or $q$ increases.
\end{proposition}
The proposition gives both conditions of Definition~\ref{def:preserve} for $u_k(i) = e_k(i)$, with $u^0_k(i) = 2 \log p$ and $h(p) = \log(2 - p)$. The region acts only through $\alpha q$, and it raises the score above $2 \log p$ by less than $\log 2$, never above $\log p$. The limit is largest where $p$ is small, which is where a normal patch inside a lesion region lies, and it vanishes as $p$ approaches 1 (Supp.~\ref{app:method}). The bound holds for any trained parameters, although training moves the patch box and with it $p$.

\begin{remark}[Conditioning on the intersection]
\label{rem:share}
A more direct instance score would condition on both boxes, $\pi(C_k \mid B_i \cap R_t)$. It divides by the volume of $B_i \cap R_t$, so a small intersection inside $C_k$ gives a high probability even when $B_i$ lies mostly outside $C_k$. Supp.~\ref{app:proofs} gives an example in one dimension. The region can raise this score without a limit, and condition (b) of Definition~\ref{def:preserve} fails. 
\end{remark}

\begin{table*}[t]
\centering
\def\draftcolorname{black}\color{black}
\footnotesize
\setlength{\tabcolsep}{3pt}
\resizebox{\textwidth}{!}{%
\begin{tabular}{lcccccccccccc}
\toprule
 & \multicolumn{3}{c}{BRACS} & \multicolumn{3}{c}{CAMELYON16} & \multicolumn{3}{c}{PANDA} & \multicolumn{3}{c}{UCEC} \\
\cmidrule(lr){2-4}\cmidrule(lr){5-7}\cmidrule(lr){8-10}\cmidrule(lr){11-13}
Method & BAcc & AUROC & F1 & BAcc & AUROC & F1 & BAcc & AUROC & F1 & BAcc & AUROC & F1 \\
\midrule
DSMIL\,\cite{li2021dual} & \textcolor{gray!65}{43.0\,$\pm$\,8.5} & \textcolor{gray!65}{84.4\,$\pm$\,4.4} & \textbf{40.3\,$\pm$\,8.0} & \textcolor{gray!65}{93.2\,$\pm$\,2.7} & \textcolor{gray!65}{94.8\,$\pm$\,3.7} & \textcolor{gray!65}{93.4\,$\pm$\,2.5} & \textcolor{gray!65}{59.8\,$\pm$\,1.9} & \textcolor{gray!65}{90.6\,$\pm$\,0.5} & \textcolor{gray!65}{59.3\,$\pm$\,2.0} & \textcolor{gray!65}{77.0\,$\pm$\,7.9} & \textbf{88.9\,$\pm$\,3.1} & \textcolor{gray!65}{78.3\,$\pm$\,6.0} \\
CS-MIL\,\cite{deng2024crossscale} & \textcolor{gray!65}{38.8\,$\pm$\,8.5} & \textcolor{gray!65}{85.0\,$\pm$\,5.3} & \textcolor{gray!65}{33.2\,$\pm$\,9.7} & \textcolor{gray!65}{93.5\,$\pm$\,2.3} & \textcolor{gray!65}{96.9\,$\pm$\,3.5} & \textcolor{gray!65}{93.9\,$\pm$\,2.0} & \textcolor{gray!65}{62.2\,$\pm$\,1.3} & \textcolor{gray!65}{91.8\,$\pm$\,0.2} & \textcolor{gray!65}{62.7\,$\pm$\,1.3} & \textbf{79.4\,$\pm$\,4.9} & \textcolor{gray!65}{87.6\,$\pm$\,3.2} & \textbf{80.4\,$\pm$\,4.1} \\
ISSF\,\cite{yu2026enhancing} & \textcolor{gray!65}{39.3\,$\pm$\,8.8} & \textcolor{gray!65}{85.7\,$\pm$\,2.6} & \textcolor{gray!65}{35.7\,$\pm$\,7.9} & \textcolor{gray!65}{94.7\,$\pm$\,3.7} & \textcolor{gray!65}{97.4\,$\pm$\,3.1} & \textcolor{gray!65}{95.2\,$\pm$\,3.1} & \textcolor{gray!65}{61.5\,$\pm$\,1.5} & \textcolor{gray!65}{91.7\,$\pm$\,0.4} & \textcolor{gray!65}{61.3\,$\pm$\,1.5} & \textbf{80.0\,$\pm$\,5.3} & \textbf{89.1\,$\pm$\,2.3} & \textbf{81.4\,$\pm$\,4.5} \\
CrossFusion\,\cite{soraki2026crossfusion} & \textcolor{gray!65}{39.8\,$\pm$\,6.8} & \textcolor{gray!65}{85.8\,$\pm$\,2.8} & \textcolor{gray!65}{36.4\,$\pm$\,8.6} & \textcolor{gray!65}{94.3\,$\pm$\,4.5} & \textcolor{gray!65}{96.6\,$\pm$\,4.2} & \textcolor{gray!65}{94.5\,$\pm$\,4.1} & \textcolor{gray!65}{62.7\,$\pm$\,1.5} & \textcolor{gray!65}{91.9\,$\pm$\,0.4} & \textcolor{gray!65}{62.8\,$\pm$\,1.4} & \textcolor{gray!65}{77.4\,$\pm$\,7.6} & \textcolor{gray!65}{86.4\,$\pm$\,3.0} & \textcolor{gray!65}{77.0\,$\pm$\,5.5} \\
\midrule
H$^2$-MIL\,\cite{hou2022hierarchical} & \textcolor{gray!65}{39.5\,$\pm$\,4.7} & \textcolor{gray!65}{83.1\,$\pm$\,2.6} & \textcolor{gray!65}{38.1\,$\pm$\,6.1} & \textcolor{gray!65}{79.9\,$\pm$\,2.5} & \textcolor{gray!65}{87.3\,$\pm$\,3.4} & \textcolor{gray!65}{80.4\,$\pm$\,2.0} & \textcolor{gray!65}{62.5\,$\pm$\,1.2} & \textcolor{gray!65}{92.0\,$\pm$\,0.2} & \textcolor{gray!65}{62.9\,$\pm$\,1.1} & \textcolor{gray!65}{74.0\,$\pm$\,2.7} & \textcolor{gray!65}{85.5\,$\pm$\,3.5} & \textcolor{gray!65}{76.0\,$\pm$\,2.4} \\
DAS-MIL\,\cite{Bontempo2023_MICCAI} & \textcolor{gray!65}{36.3\,$\pm$\,8.9} & \textcolor{gray!65}{81.4\,$\pm$\,5.2} & \textcolor{gray!65}{30.6\,$\pm$\,8.6} & \textcolor{gray!65}{88.1\,$\pm$\,5.8} & \textcolor{gray!65}{92.1\,$\pm$\,3.5} & \textcolor{gray!65}{89.2\,$\pm$\,5.4} & \textcolor{gray!65}{62.1\,$\pm$\,2.5} & \textcolor{gray!65}{92.0\,$\pm$\,0.4} & \textcolor{gray!65}{62.1\,$\pm$\,2.8} & \textcolor{gray!65}{76.7\,$\pm$\,7.1} & \textcolor{gray!65}{86.3\,$\pm$\,4.5} & \textcolor{gray!65}{77.2\,$\pm$\,6.0} \\
MS-RGCN\,\cite{bazargani2024msrgcn} & \textcolor{gray!65}{40.4\,$\pm$\,4.3} & \textcolor{gray!65}{86.9\,$\pm$\,3.1} & \textcolor{gray!65}{36.6\,$\pm$\,4.2} & \textcolor{gray!65}{92.4\,$\pm$\,4.1} & \textcolor{gray!65}{95.0\,$\pm$\,3.9} & \textcolor{gray!65}{92.8\,$\pm$\,3.3} & \textcolor{gray!65}{62.5\,$\pm$\,1.5} & \textcolor{gray!65}{92.0\,$\pm$\,0.5} & \textcolor{gray!65}{62.8\,$\pm$\,1.4} & \textcolor{gray!65}{78.1\,$\pm$\,4.5} & \textbf{88.4\,$\pm$\,3.3} & \textcolor{gray!65}{79.4\,$\pm$\,3.1} \\
KMG-Mamba\,\cite{duan2025kmgmamba} & \textcolor{gray!65}{36.6\,$\pm$\,3.2} & \textcolor{gray!65}{84.2\,$\pm$\,3.8} & \textcolor{gray!65}{34.0\,$\pm$\,3.7} & \textcolor{gray!65}{90.5\,$\pm$\,5.6} & \textcolor{gray!65}{95.8\,$\pm$\,3.2} & \textcolor{gray!65}{90.7\,$\pm$\,5.3} & \textcolor{gray!65}{62.5\,$\pm$\,0.9} & \textcolor{gray!65}{92.0\,$\pm$\,0.3} & \textcolor{gray!65}{62.7\,$\pm$\,0.7} & \textcolor{gray!65}{78.4\,$\pm$\,7.6} & \textcolor{gray!65}{86.8\,$\pm$\,4.7} & \textcolor{gray!65}{78.7\,$\pm$\,7.5} \\
\midrule
\rowcolor{defrow}\method{} (ours) & \textbf{43.8\,$\pm$\,7.0} & \textbf{87.4\,$\pm$\,2.5} & 39.4\,$\pm$\,7.9 & \textbf{96.0\,$\pm$\,2.9} & \textbf{97.8\,$\pm$\,2.8} & \textbf{96.1\,$\pm$\,2.8} & \textbf{63.4\,$\pm$\,1.1} & \textbf{92.2\,$\pm$\,0.2} & \textbf{63.5\,$\pm$\,1.1} & 79.1\,$\pm$\,4.9 & 87.8\,$\pm$\,2.8 & 80.1\,$\pm$\,3.1 \\
\bottomrule
\end{tabular}}
\caption{\textbf{Slide classification} (\%, five-fold mean\,$\pm$\,SD, UCEC per patient). Bold marks the best result and baselines above \method{}, gray those below \method{}.}
\label{tab:accuracy}
\end{table*}

\subsection{Slide Pooling}
\label{sec:pool}
\method{} pools instance scores rather than point embeddings, as instance-space MIL does\,\cite{wang2018revisiting}, so that the bound on each instance score carries to the slide and the contribution of each patch can be read from its score, which attention weights do not guarantee\,\cite{javed2022additive}. A CAMELYON16 slide is positive when a metastasis covers a few patches among thousands, and a mean would average away these few high scores, so \method{} uses LSE pooling\,\cite{pinheiro2015lse}, a smooth maximum, with one logit per class,
\begin{equation}
\begin{aligned}
\bar e_k &= \tau_k \Bigl[\log \sum_{i=1}^{N} \exp\bigl(e_k(i)/\tau_k\bigr) - \log N\Bigr], \\
s_k &= \operatorname{softplus}(g_k)\, \bar e_k + b_k ,
\end{aligned}
\label{eq:pool}
\end{equation}
where $\tau_k = \sigma(\eta_k) \in (0, 1)$ is a temperature learned per class, because classes differ in how many patches show them, and $g_k$ and $b_k$ are a learned weight and bias. LSE pooling increases with each instance score and the softplus keeps the weight positive, so a patch raises a class logit only through its own bounded score, and the region raises $s_k$ by less than $\operatorname{softplus}(g_k) \log 2$ (Supp.~\ref{app:method}). The class probabilities are $\operatorname{softmax}(s_1, \dots, s_K)$.

\subsection{Training Objective}
\label{sec:objective}

The objective trains the heads and the class boxes from the slide label $Y$ with a cross-entropy on the slide logits and the containment term, which pulls each patch box into its region box,
\begin{equation}
\mathcal{L} \;=\; \mathrm{CE}(s, Y) \;-\; \mu\, \frac{1}{N} \sum_{i=1}^{N} \ell\bigl(R_{t(i)} \mid B_i\bigr),
\label{eq:loss}
\end{equation}
with weight $\mu > 0$ (Supp.~\ref{app:settings}), where $t(i)$ is the region of patch $i$. As in box embeddings that encode inclusion\,\cite{vilnis2018boxlattice}, the region box should contain its patch boxes, and the term raises $\alpha_i$ so that the region can add more to the instance score. If every patch box lay fully inside its region box, $\alpha_i$ would be 1 everywhere and no longer say how much of the region applies to each patch. The trained region still changes the instance scores (Section~\ref{sec:res-use}). No term uses a patch or region label or selects patches by instance score.

\section{Experiments}
\label{sec:results}
The experiments test whether the bound reduces contextual dilution without lowering slide accuracy, and whether \method{} then calls more slides with small lesions positive.

\draftcolorfalse\color{black}%
\subsection{Experimental Setup}
\label{sec:settings}
\paragraph{Datasets.}
We evaluate \method{} on four WSI cohorts, CAMELYON16\,\cite{bejnordi2017camelyon,litjens2018camelyon} (lymph node sections, normal or metastasis), BRACS\,\cite{brancati2022bracs} (breast lesions, seven types), PANDA\,\cite{bulten2022panda} (prostate biopsies, six ISUP grades) and TCGA-UCEC\,\cite{weinstein2013tcga} (endometrial carcinoma, endometrioid or serous). All four are public, de-identified datasets collected and released by their providers, so this secondary use required no further ethics review. Each cohort is split into five patient-disjoint folds in which every slide is tested once. Slide, class, region and patch counts and the data sources are in Supp.~Tables~\ref{tab:app-data} and~\ref{tab:app-classes}.

\paragraph{Baselines.}
We compare \method{} with eight MS-MIL methods, four that fuse the two magnifications by concatenation or attention, DSMIL\,\cite{li2021dual}, CS-MIL\,\cite{deng2024crossscale}, ISSF\,\cite{yu2026enhancing} and CrossFusion\,\cite{soraki2026crossfusion}, and four that pass messages on a graph of patch and region nodes, H$^2$-MIL\,\cite{hou2022hierarchical}, DAS-MIL\,\cite{Bontempo2023_MICCAI}, MS-RGCN\,\cite{bazargani2024msrgcn} and KMG-Mamba\,\cite{duan2025kmgmamba}. All use the same features, folds and training protocol. How each combines the two magnifications is in Supp.~Table~\ref{tab:app-baselines}.

\paragraph{Implementation details.}
Patches (\magn{20}, $\approx$112~\textmu m wide) and regions (\magn{5}, $\approx$448~\textmu m wide) are encoded by frozen CONCH into 512-dimensional features\,\cite{lu2024conch}. \method{} uses head width 256, box dimension $d = 32$, Gumbel scale $\beta = 0.1$, LSE temperatures $\tau_k$ starting at 0.5 and containment weight $\mu = 0.15$ (Supp.~\ref{app:settings}). We set these values once without tuning and use them on all four cohorts, and Supp.~Table~\ref{tab:app-sensitivity} varies $\mu$, the head width, $d$ and $\beta$. We train with AdamW\,\cite{loshchilov2019adamw}, learning rate $10^{-4}$, weight decay $10^{-3}$, one slide per step, at most 30 epochs, early stopping on validation cross-entropy (patience 5, baselines in Supp.~\ref{app:settings}).

\draftcolorfalse\color{black}

\subsection{Slide Classification}
\label{sec:res-acc}\label{sec:res-general}
Although the bound limits what the region can add, \method{} has the highest balanced accuracy (BAcc) and AUROC among the MS-MIL models on BRACS, CAMELYON16 and PANDA (Table~\ref{tab:accuracy}). Section~\ref{sec:res-small} locates its gain on CAMELYON16. On UCEC it is third in BAcc and fourth in AUROC. There, region-only models (\magn{5}) are within 4.6 points of the single-scale models (7.9 to 8.6 below on CAMELYON16, Supp.~Table~\ref{tab:app-single}).

\draftcolorfalse\color{black}
\subsection{Contextual Dilution in \method{}}
\label{sec:res-errors}\label{sec:res-use}
\begin{figure*}[t]
\centering
\includegraphics{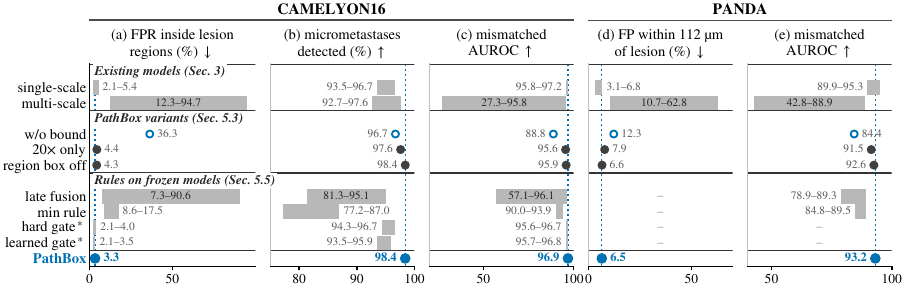}
\caption{\textbf{Contextual dilution in \method{} and in rules on frozen models} (test, five-fold means). (b) Micrometastases of 0.2 to 2~mm, more than 2~mm from a larger one. (d) Normal patches within 112~\textmu m of a lesion above the 99th percentile on normal slides. Bars span DSMIL, CS-MIL, ISSF and DAS-MIL ($^\ast$the first three), dots are single models, the dashed line marks \method{} and a dash a value not measured.}
\label{fig:dilution}
\vspace{-2mm}
\end{figure*}

By Proposition~\ref{prop:open} the region raises an instance score by less than $\log 2$ and never above $\log p$, so it can carry the label of a lesion region into a normal patch only within this limit. We test this with the measures of Section~\ref{sec:analysis} on CAMELYON16 (Figure~\ref{fig:dilution}). Without the bound, \method{} predicts 36.3\% of the normal patches inside lesion regions as lesion (Figure~\ref{fig:dilution}a), within the range of the four multi-scale models of Table~\ref{tab:patch}. With the bound it predicts 3.3\%, below all four, and its mismatched AUROC rises from 88.8 to 96.9, above all four (Figure~\ref{fig:dilution}c). PANDA lesion regions hold few normal patches, so we count those within 112~\textmu m of a lesion (Figure~\ref{fig:dilution}d). The bound lowers this rate from 12.3\% to 6.5\%, within the single-scale range, and raises mismatched AUROC from 84.4 to 93.2, above all four (Figure~\ref{fig:dilution}e). The single-scale model of \method{} gets 91.5, 1.7 points lower.

Turning the region box off raises the FPR to 4.3\% and lowers the mismatched AUROC to 95.9, so the region still moves mismatched patches toward their own label. On matched patches, the bound lowers the AUROC from 98.5 to 96.6, against 97.7 for the single-scale model.

\begin{table}[t]
\centering
\scriptsize
\setlength{\tabcolsep}{1.6pt}
\resizebox{\columnwidth}{!}{%
\begin{tabular}{@{}>{\raggedright\arraybackslash}p{1.08in}*{6}{>{\centering\arraybackslash}p{0.335in}}@{}}
\toprule
 & \multicolumn{4}{c}{slide BAcc} & \multicolumn{2}{c}{CAMELYON16} \\
\cmidrule(lr){2-5}\cmidrule(l){6-7}
 & BRACS & C16 & PANDA & UCEC & small & FPR$\downarrow$ \\
\midrule
\multicolumn{7}{@{}l}{\textit{(a) Instance score (Eq.~\eqref{eq:evidence})}} \\
\rowcolor{defrow}\hspace{3pt}\textbf{Bounded (default)} & \textbf{43.8} & \textbf{96.0} & \textbf{63.4} & \textbf{79.1} & \textbf{90.9} & \textbf{3.3} \\
\hspace{3pt}w/o cap & \textcolor{gray!65}{35.6} & \textcolor{gray!65}{75.8} & 63.6 & \textcolor{gray!65}{76.6} & \textcolor{gray!65}{34.1} & 2.5 \\
\hspace{3pt}w/o $(1 - p)$ & \textcolor{gray!65}{39.7} & \textcolor{gray!65}{95.0} & \textcolor{gray!65}{62.8} & 79.6 & \textcolor{gray!65}{87.5} & 3.1 \\
\hspace{3pt}Product $p\,\alpha q$ & \textcolor{gray!65}{43.5} & \textcolor{gray!65}{94.6} & \textcolor{gray!65}{62.9} & 79.1 & \textcolor{gray!65}{87.5} & 2.6 \\
\hspace{3pt}w/o bound & \textcolor{gray!65}{36.3} & \textcolor{gray!65}{85.9} & 63.8 & \textcolor{gray!65}{73.1} & \textcolor{gray!65}{58.0} & \textcolor{gray!65}{36.3} \\
\hspace{3pt}w/o $\alpha_i$ & 45.5 & \textcolor{gray!65}{94.5} & \textcolor{gray!65}{63.3} & 79.5 & \textcolor{gray!65}{87.5} & \textcolor{gray!65}{4.1} \\
\midrule
\multicolumn{7}{@{}l}{\textit{(b) Use of the region}} \\
\rowcolor{defrow}\hspace{3pt}\textbf{Own region (default)} & \textbf{43.8} & \textbf{96.0} & \textbf{63.4} & \textbf{79.1} & \textbf{90.9} & \textbf{3.3} \\
\hspace{3pt}\magn{20} only & 46.2 & \textcolor{gray!65}{93.1} & \textcolor{gray!65}{63.0} & \textcolor{gray!65}{78.4} & \textcolor{gray!65}{85.2} & \textcolor{gray!65}{4.4} \\
\hspace{3pt}Region in the patch head & \textcolor{gray!65}{42.5} & \textcolor{gray!65}{94.3} & \textcolor{gray!65}{63.0} & 79.5 & \textcolor{gray!65}{87.5} & \textcolor{gray!65}{34.7} \\
\hspace{3pt}Shuffled in the slide & 44.1 & \textcolor{gray!65}{95.2} & \textcolor{gray!65}{63.0} & \textcolor{gray!65}{78.4} & \textcolor{gray!65}{88.6} & -- \\
\hspace{3pt}w/o containment & 45.8 & \textcolor{gray!65}{93.4} & \textcolor{gray!65}{62.8} & \textcolor{gray!65}{78.6} & \textcolor{gray!65}{83.0} & \textcolor{gray!65}{7.1} \\
\hspace{3pt}w/o $\alpha_i$, containment & 44.1 & \textcolor{gray!65}{95.0} & \textcolor{gray!65}{62.8} & \textcolor{gray!65}{78.0} & \textcolor{gray!65}{86.4} & \textcolor{gray!65}{38.6} \\
\midrule
\multicolumn{7}{@{}l}{\textit{(c) Representation}} \\
\rowcolor{defrow}\hspace{3pt}\textbf{Boxes (default)} & \textbf{43.8} & \textbf{96.0} & \textbf{63.4} & \textbf{79.1} & \textbf{90.9} & \textbf{3.3} \\
\hspace{3pt}Point & \textcolor{gray!65}{35.4} & \textcolor{gray!65}{65.6} & \textcolor{gray!65}{57.7} & \textcolor{gray!65}{74.2} & \textcolor{gray!65}{39.8} & \textcolor{gray!65}{19.5} \\
\hspace{3pt}Bounded point & \textcolor{gray!65}{39.4} & \textcolor{gray!65}{93.0} & \textcolor{gray!65}{63.2} & \textcolor{gray!65}{77.3} & \textcolor{gray!65}{84.1} & \textcolor{gray!65}{8.0} \\
\hspace{3pt}Gaussian, membership & \textcolor{gray!65}{41.8} & \textcolor{gray!65}{92.6} & \textcolor{gray!65}{63.3} & 81.5 & \textcolor{gray!65}{81.8} & 2.3 \\
\hspace{3pt}Gaussian, overlap & \textcolor{gray!65}{40.8} & \textcolor{gray!65}{93.9} & \textcolor{gray!65}{63.3} & \textcolor{gray!65}{78.5} & \textcolor{gray!65}{84.1} & 1.8 \\
\midrule
\multicolumn{7}{@{}l}{\textit{(d) Pooling}} \\
\rowcolor{defrow}\hspace{3pt}\textbf{LSE (default)} & \textbf{43.8} & \textbf{96.0} & \textbf{63.4} & \textbf{79.1} & \textbf{90.9} & \textbf{3.3} \\
\hspace{3pt}LSE, fixed $\tau_k$ & 45.3 & \textcolor{gray!65}{94.8} & \textcolor{gray!65}{62.1} & 79.1 & \textcolor{gray!65}{88.6} & \textcolor{gray!65}{3.5} \\
\hspace{3pt}Mean & \textcolor{gray!65}{29.7} & \textcolor{gray!65}{63.7} & \textcolor{gray!65}{61.2} & \textcolor{gray!65}{71.0} & \textcolor{gray!65}{20.5} & 2.1 \\
\hspace{3pt}Attention & \textcolor{gray!65}{40.2} & \textcolor{gray!65}{93.0} & 64.4 & 79.1 & \textcolor{gray!65}{79.5} & -- \\
\midrule
\multicolumn{7}{@{}l}{\textit{(e) Box type}} \\
\rowcolor{defrow}\hspace{3pt}\textbf{Gumbel (default)} & \textbf{43.8} & \textbf{96.0} & \textbf{63.4} & \textbf{79.1} & \textbf{90.9} & \textbf{3.3} \\
\hspace{3pt}Softplus & \textcolor{gray!65}{39.4} & \textcolor{gray!65}{92.1} & \textcolor{gray!65}{62.5} & \textcolor{gray!65}{78.9} & \textcolor{gray!65}{78.4} & \textcolor{gray!65}{4.2} \\
\bottomrule
\end{tabular}}
\caption{\textbf{Ablations of \method{}} (test, five-fold means). Bold and shaded marks \method{}, gray a result worse than it. Small is the share of CAMELYON16 slides with a metastasis below 2~mm called positive (of 88), and FPR the share of normal patches inside lesion regions predicted as lesion (Figure~\ref{fig:dilution}a). A dash marks a measure that does not apply.}
\label{tab:ablation}
\vspace{-2mm}
\end{table}

\begin{figure}[t]
\centering
\includegraphics{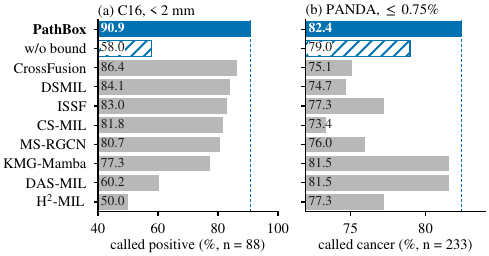}
\caption{\textbf{Slides with small lesions called positive} (test, five folds pooled, baselines sorted by value). (a) CAMELYON16, largest metastasis below 2~mm. (b) PANDA, tumor in at most 0.75\% of the tissue.}
\label{fig:small-lesion}
\vspace{-2mm}
\end{figure}

\subsection{Slides with Small Metastases}
\label{sec:res-small}
In the other direction, contextual dilution can leave a slide negative, because a small lesion lies in normal regions. Figure~\ref{fig:small-lesion} counts the slides with small lesions that each model calls positive. On CAMELYON16 \method{} calls 90.9\% of them positive, against at most 86.4\% for the baselines and 58.0\% without the bound, and on PANDA it calls the largest share of them cancer. It calls every slide with a larger metastasis positive, as seven of the eight baselines do, and 2.9\% of the normal slides (baselines 1.3 to 10.9\%), so its higher BAcc on CAMELYON16 comes from the small metastases.

\subsection{Simpler Remedies}
\label{sec:res-remedies}\label{sec:small}\label{sec:adds}

Rules on frozen single-scale and region-only models could also limit the region (Figure~\ref{fig:dilution}). Late fusion adds the two scores\,\cite{kittler1998combining}, the min rule keeps the smaller one, and two gates add the region score only where the \magn{20} score exceeds a threshold. Late fusion has no bound and predicts 7.3 to 90.6\% of the normal patches inside lesion regions as lesion (Figure~\ref{fig:dilution}a). The min rule does not shrink the effect of the region as $p$ grows (Definition~\ref{def:preserve}(b), Supp.~\ref{app:general}) and detects fewer micrometastases (Figure~\ref{fig:dilution}b). The two gates keep the FPR at 2.1 to 4.0\%, but their BAcc (91.6 to 93.5) is within 1.0 point of the single-scale models and their matched AUROC changes at most $+0.1$, so they gain little from the region, and need two trained models and a tuned threshold. \method{} needs one model and gains 2.9 BAcc points on CAMELYON16 over its single-scale model (Table~\ref{tab:ablation}).

\def\draftcolorname{black}\color{black}

\subsection{Ablations and Controls}
\label{sec:res-why}

\label{sec:res-ablation}\label{sec:res-x5}
\textbf{(a) Instance score} (Table~\ref{tab:ablation} and Supp.~\ref{app:notes}). Without the bound ($\log \pi(C_k \mid B_i \cap R_t)$) both errors of Sections~\ref{sec:res-errors} and~\ref{sec:res-small} return, and without the cap $\log p_k(i)$ CAMELYON16 BAcc falls to 75.8.
\textbf{(b) Use of the region.} On \magn{20} alone or with a region from elsewhere in the slide, \method{} calls fewer slides with small metastases positive (85.2 and 88.6\%), and without the containment term and $\alpha_i$ the FPR rises to 38.6\%. When the patch head also reads the region, the FPR rises to 34.7\%, CAMELYON16 BAcc is 94.3 and 87.5\% of these slides are called positive.
\textbf{(c) Representation.} The point embedding predicts 19.5\% of the normal patches in lesion regions as lesion. A bounded point or Gaussian embedding lowers this to 1.8--8.0\% but stays 2.1 to 3.4 BAcc points below \method{} on CAMELYON16.
\textbf{(d) Pooling.} Mean pooling falls to 63.7 BAcc on CAMELYON16 and calls 20.5\% of the slides with small metastases positive. Gated attention\,\cite{ilse2018attention} is 3.0 points lower.
\textbf{(e) Box type.} A softplus box ($\beta = 0$) is 3.9 BAcc points lower on CAMELYON16.

\subsection{Lesion Maps on Slides}
\label{sec:res-maps}
On the BRACS invasive carcinoma slide of Supp.~Figure~\ref{fig:maps-main}, DSMIL and CS-MIL mark 26.1 and 26.6\% of the other patches and \method{} 4.6\%. On the CAMELYON16 micrometastasis slide, \method{} has the highest Dice (40.0) and marks the fewest other patches (0.3\%).

\def\draftcolorname{black}\color{black}
\subsection{Inference Time}
\label{sec:res-time}\label{sec:res-cost}
\begin{figure}[t]
\centering
\includegraphics{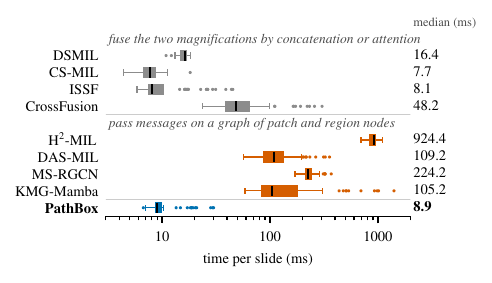}
\caption{\textbf{Time per slide} (80 CAMELYON16 test slides, log axis), ordered as in Section~\ref{sec:settings}. Boxes span the quartiles, and the median is on the right.}
\label{fig:cost}
\vspace{-2mm}
\end{figure}

Figure~\ref{fig:cost} times one forward pass per CAMELYON16 test slide. \method{} takes 8.9~ms, in the range of DSMIL, CS-MIL and ISSF, as each patch meets only its own region box and the $K$ class boxes, which adds $O(NKd)$ for $N$ patches. Comparing each patch with all others, as CrossFusion and KMG-Mamba do at $O(NM)$ and $O(N^2)$, makes the time grow faster with $N$, and H$^2$-MIL and MS-RGCN take 0.2 to 0.9~s even at small $N$ (Supp.~Table~\ref{tab:app-cost}).

\section{Related Work}
\label{sec:related}

\paragraph{Multi-scale MIL.}
MIL pools the patch features of a WSI into one prediction, with attention\,\cite{ilse2018attention,lu2021clam}, transformers\,\cite{shao2021transmil}, pseudo-bags\,\cite{zhang2022dtfd}, regularized attention\,\cite{zhang2024acmil,tang2023mhim}, instance graphs\,\cite{kim2025micromil} or re-embedded features\,\cite{tang2024rrt}, mostly on pathology foundation encoders\,\cite{wang2022ctranspath,chen2024uni,lu2024conch,vorontsov2024virchow}. MS-MIL methods add a lower magnification by fusing the region into the point embedding of each patch\,\cite{li2021dual,deng2024crossscale,xiang2023mran,yu2026enhancing,lan2025hierarchical}, by passing messages between patch and region nodes\,\cite{hou2022hierarchical,Bontempo2023_MICCAI,bazargani2024msrgcn,guo2023higt,cersovsky2023regional,wong2025hivemil} or by choosing where to zoom\,\cite{ijcai2023p176,thandiackal2022zoommil}. Cross-scale information can also enter earlier, when the encoder is pretrained\,\cite{kim2026patchjepa}. The fusion and graph models we test let the region act on one point embedding per patch without a limit (Section~\ref{sec:analysis}). \method{} keeps the region out of the patch box and lets it change each instance score only within a bound set by the patch box (Proposition~\ref{prop:open}).

\paragraph{Box embeddings.}
Boxes entered MIL early, with a bag positive when an axis-parallel rectangle contains one of its instances\,\cite{dietterich1997rectangles,tao2004boxcounting}. Box embeddings later represented concepts as boxes whose volume ratios are conditional probabilities\,\cite{vilnis2018boxlattice}, trained with smoothed and Gumbel boxes\,\cite{li2019smoothing,dasgupta2020gumbel}, and served hierarchies, queries, labels, image overlap and task relations\,\cite{dasgupta2021joint,ren2020query2box,patel2022modeling,rau2020overlap,daroya2024task2box}. Order, Gaussian and hyperbolic embeddings also encode inclusion\,\cite{vendrov2016order,vilnis2015gaussian,he2015kg2e,nickel2017poincare,nickel2018lorentz}, in pathology as well\,\cite{huang2025hyperpath}. These works give each input one region of the space. \method{} gives each magnification its own box and bounds through their intersection how the region changes the patch.

\section{Conclusion}
\label{sec:conclusion}\label{sec:discussion}
We aimed to use the region in MS-MIL without replacing the patch evidence. In the MS-MIL models we test, whose point embedding mixes the two magnifications, the region can override the patch in both directions. Normal tissue at a lesion border is predicted as lesion, lesion patches in normal regions as normal, and slides whose only lesion is small are missed more often (contextual dilution). \method{} keeps one box per magnification and lets the region raise an instance score only through their intersection, within a bound set by the patch box. On CAMELYON16 this cuts false positives inside lesion regions from 36.3 to 3.3\% and calls 90.9\% of slides with small metastases positive (baselines at most 86.4\%), with comparable accuracy on four cohorts.

\paragraph{Limitations.} The slide-logit bound depends on a learned weight (Sec.~\ref{sec:pool}), and the model reads two magnifications with a fixed $4 \times 4$ region. The bound also limits the region where it helps (matched AUROC 98.5 to 96.6, Sec.~\ref{sec:res-errors}), and one box per class cannot fit a class with separate clusters. Boxes at every pyramid level and clinical studies remain future work.

\paragraph{Societal impact.} \method{} targets slides whose only lesion is small, where a miss changes the diagnosis. It marks fewer normal patches but can miss lesions, so a pathologist must review its output.

\section*{Acknowledgements}
This work was supported by the National Research Foundation of Korea (NRF) grant funded by the Korean government (MSIT) (No.RS-2022-NR068758). Jongwoo Kim was supported by the National Research Foundation of Korea (NRF) grant funded by the Korean government (MSIT) (No.NRF-2025-25432820).

\section*{LLM Usage Statement}
We used Claude (Anthropic) to edit the text of all sections, to help write the training code, to write and revise the analysis and figure scripts, to check numbers and cross-references against the result files, and to review the whole paper. The authors checked all content and results and take full responsibility for them.

{\small
\bibliographystyle{ieeenat_fullname}
\bibliography{references}

}

\clearpage
\setcounter{section}{0}\setcounter{table}{0}\setcounter{figure}{0}\setcounter{equation}{0}
\renewcommand{\thesection}{\Alph{section}}
\renewcommand{\thetable}{S\arabic{table}}
\renewcommand{\thefigure}{S\arabic{figure}}
\renewcommand{\theequation}{S\arabic{equation}}

\section{Proofs}
\label{app:proofs}
The proofs use three published facts and the form of the instance score (Eq.~\eqref{eq:evidence}).
(F1) Lemma~1 of Dasgupta et al.\,\cite{dasgupta2020gumbel} states that if $X \sim \mathrm{MaxGumbel}(\mu_x, \beta)$ and $Y \sim \mathrm{MaxGumbel}(\mu_y, \beta)$, then $\max(X, Y) \sim \mathrm{MaxGumbel}(\beta \ln(e^{\mu_x/\beta} + e^{\mu_y/\beta}), \beta)$, and the min of MinGumbel variables is MinGumbel with location $-\beta \ln(e^{-\mu_x/\beta} + e^{-\mu_y/\beta})$. The corners of an intersection of Gumbel boxes are therefore those of Eq.~\eqref{eq:meet}.
(F2) Following Sec.~4.2 of\,\cite{dasgupta2020gumbel}, the side length of a Gumbel box is $m(x) = \beta \log(1 + \exp(x/\beta - 2\gamma))$ with the Euler--Mascheroni constant $\gamma$, so its volume is
\begin{equation}
\mathrm{vol}_\beta(U) = \prod_{j=1}^{d} \beta \log\Bigl(1 + \exp\Bigl(\frac{U^{+}_j - U^{-}_j}{\beta} - 2\gamma\Bigr)\Bigr),
\label{eq:vol}
\end{equation}
 and, as in their Sec.~4.1, a conditional probability is the ratio of two volumes.
(F3) By Sec.~3 of Vilnis et al.\,\cite{vilnis2018boxlattice}, the meet of two exact boxes is the box $\prod_i [\max(x_{m,i}, y_{m,i}), \min(x_{M,i}, y_{M,i})]$, empty when they are disjoint, and probabilities are box volumes under the uniform measure.

\paragraph{Proposition~\ref{prop:bound}.}
By (F1), $W \cap (U \cap V)$ is the intersection of the three boxes, with corners given by Eq.~\eqref{eq:meet}. Its lower corner exceeds that of $W \cap U$ in every dimension, and its upper corner lies below that of $W \cap U$. Each factor of Eq.~\eqref{eq:vol} (F2) increases with the side length, so $\mathrm{vol}(W \cap (U \cap V)) \le \mathrm{vol}(W \cap U)$, and the bound against $W \cap V$ follows in the same way. For exact boxes, (F3) gives $W \cap U \cap V \subseteq W \cap U$ and $\subseteq W \cap V$, and volume is monotone under inclusion. \hfill$\square$

\paragraph{Proposition~\ref{prop:open}.}
The Gumbel intersection of Eq.~\eqref{eq:meet} (F1) is a log-sum-exp per corner and is therefore associative, so $B_i \cap (C_k \cap R_t)$ is the intersection of the three boxes. By Proposition~\ref{prop:bound} with $W = B_i$, $U = C_k$ and $V = R_t$, its volume is at most $\mathrm{vol}(B_i \cap C_k)$ and at most $\mathrm{vol}(B_i \cap R_t)$, so $q \le p$ and $q \le \alpha$. Every conditional probability lies in $(0, 1)$, so $0 \le \alpha q \le q \le p$ and $p^2 \le p\,[p + (1-p)\,\alpha q] \le p^2 (2 - p) \le p$. The bracket of Eq.~\eqref{eq:evidence} increases with $\alpha$ and $q$. \hfill$\square$

\paragraph{Example for Remark~\ref{rem:share}.}
Let $C_k = R_t = [1, 2]$ and $B_i = [1 - L, 1 + \epsilon]$ with $L > 0$, $0 < \epsilon \le 1$ and exact volumes ($d = 1$). Then $P(C_k \mid B_i) = \epsilon / (L + \epsilon)$ goes to 0 as $L$ grows, while $B_i \cap R_t = [1, 1 + \epsilon]$ lies inside $C_k$ and $P(C_k \mid B_i \cap R_t) = 1$.

\section{Experimental Details}
\label{app:settings}

\paragraph{Cohorts.} Table~\ref{tab:app-data} lists the slides, cases, \magn{5} regions and \magn{20} patches of each cohort. A region is a \magn{5} tile with at least one tissue patch, and the patches are its \magn{20} tissue tiles, at most 16 per region. Table~\ref{tab:app-classes} lists the classes.

\begin{table}[!htbp]
\centering
\footnotesize
\setlength{\tabcolsep}{2pt}
\begin{tabular}{@{}lrrrrrr@{}}
\toprule
 & & & \multicolumn{2}{c}{\magn{5} regions} & \multicolumn{2}{c}{\magn{20} patches} \\
\cmidrule(lr){4-5}\cmidrule(l){6-7}
Cohort & Slides & Cases & total & per slide & total & per slide \\
\midrule
CAMELYON16 & 399 & 399 & 667{,}392 & 1201 & 9{,}251{,}608 & 15{,}081 \\
BRACS & 547 & 189 & 463{,}905 & 810 & 6{,}275{,}265 & 10{,}539 \\
PANDA & 10{,}615 & 10{,}615 & 564{,}944 & 53 & 6{,}621{,}112 & 619 \\
UCEC & 526 & 468 & 465{,}433 & 700 & 7{,}019{,}870 & 10{,}662 \\
\bottomrule
\end{tabular}
\caption{\textbf{Cohorts.} Cases are the units kept together in the folds. Per-slide counts are medians. The slides come from CAMELYON16\,\cite{bejnordi2017camelyon}, BRACS\,\cite{brancati2022bracs}, PANDA\,\cite{bulten2022panda} and the diagnostic slides of TCGA-UCEC\,\cite{weinstein2013tcga}.}
\label{tab:app-data}
\end{table}

\begin{table}[!htbp]
\centering
\footnotesize
\setlength{\tabcolsep}{3pt}
\begin{tabular}{@{}llr>{\raggedright\arraybackslash}p{0.44\columnwidth}@{}}
\toprule
Cohort & Class & Slides & Description \\
\midrule
CAMELYON16 & normal & 239 & no metastasis \\
 & tumor & 160 & metastasis of breast cancer (macrometastasis, micrometastasis or isolated tumor cells) \\
\midrule
BRACS & N & 44 & normal breast tissue \\
 & PB & 147 & pathological benign, benign changes without atypia \\
 & UDH & 74 & usual ductal hyperplasia, benign proliferation in the ducts \\
 & FEA & 41 & flat epithelial atypia, one or a few layers of atypical cells lining the ducts \\
 & ADH & 48 & atypical ductal hyperplasia, atypical proliferation that falls short of DCIS in extent \\
 & DCIS & 61 & ductal carcinoma in situ, carcinoma confined to the ducts \\
 & IC & 132 & invasive carcinoma, carcinoma beyond the ducts \\
\midrule
PANDA & ISUP 0 & 2891 & no cancer \\
 & ISUP 1 & 2666 & Gleason score 3+3 \\
 & ISUP 2 & 1343 & Gleason score 3+4 \\
 & ISUP 3 & 1242 & Gleason score 4+3 \\
 & ISUP 4 & 1249 & Gleason score 4+4, 3+5 or 5+3 \\
 & ISUP 5 & 1224 & Gleason score 4+5, 5+4 or 5+5 \\
\midrule
UCEC & endometrioid & 400 & endometrioid carcinoma, gland-forming \\
 & serous & 126 & serous carcinoma, high grade, papillary or glandular \\
\bottomrule
\end{tabular}
\caption{\textbf{Classes.} BRACS groups its classes as benign (N, PB, UDH), atypical (FEA, ADH) and malignant (DCIS, IC). PANDA grades follow the ISUP grade groups of the Gleason score.}
\label{tab:app-classes}
\end{table}

\begin{figure*}[!t]
\centering
\includegraphics[width=0.8\textwidth]{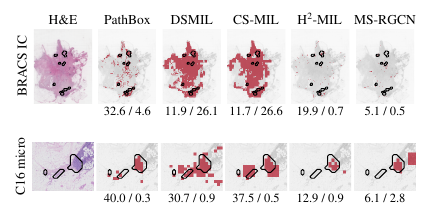}
\caption{\textbf{Lesion maps of Section~\ref{sec:res-maps}} (test, multi-scale models). Red marks patches whose instance score exceeds the 99th percentile of the model's scores on the normal test slides, and the black outline is the annotation. Below each map are the Dice and the share of the patches outside the annotation marked red (\%). H$^2$-MIL and MS-RGCN give no instance score, and their maps threshold gradient$\times$input instead.}
\label{fig:maps-main}
\end{figure*}

\paragraph{Labels and folds.} On CAMELYON16 the patch labels come from the lesion annotations. On PANDA they come from the label masks of the Radboud slides, where Gleason patterns 3--5 are cancer. The PANDA patch measures use the Radboud slides with cancer and all slides without cancer. For Figure~\ref{fig:maps-main} the BRACS annotations are the DCIS and invasive carcinoma ROIs. The validation slides of a fold come from its four training folds. On UCEC, each patient is scored by the mean probability over the patient's slides.

\paragraph{Tiling.} Patches and regions are 224-pixel tiles at 0.5 and 2~\textmu m per pixel, so a region holds at most 16 tissue patches.

\paragraph{\method{}.} The heads $f_{20}$ and $f_5$ are MLPs with two hidden layers of width 256. The box constants of Eq.~\eqref{eq:patchbox} are $c_0 = 0.75$ and $r_0 = 0.02$, the box dimension is $d = 32$, the Gumbel scale is $\beta = 0.1$ and the containment weight is $\mu = 0.15$ (Eq.~\eqref{eq:loss}). The LSE temperatures start at $\tau_k = 0.5$, and the pooling weight $\operatorname{softplus}(g_k)$ of Eq.~\eqref{eq:pool} starts at 5. The single-scale \method{} of Table~\ref{tab:ablation} sets $\alpha_i q_k(i) = 0$ in Eq.~\eqref{eq:evidence}, so $e_k(i) = 2 \log p_k(i)$.

\paragraph{Training.} All baselines use the optimizer, learning rate, weight decay, epoch limit and stopping rule of Section~\ref{sec:settings}. The single-scale and region-only models of Section~\ref{sec:analysis} are the same methods with the \magn{20} or the \magn{5} features fed to both inputs.

\begin{table}[!htbp]
\centering
\footnotesize
\setlength{\tabcolsep}{3pt}
\begin{tabular}{@{}*{3}{>{\raggedright\arraybackslash}p{0.31\columnwidth}}@{}}
\toprule
Method & Combination of \magn{20} and \magn{5} & Other components \\
\midrule
DSMIL\,\cite{li2021dual} & \magn{20} and \magn{5} features concatenated per patch & max-scoring patch and attention to it \\
CS-MIL\,\cite{deng2024crossscale} & per-patch embeddings of both magnifications weighted by attention & attention over scales, then over patch clusters \\
ISSF\,\cite{yu2026enhancing} & patch and region features fused per patch with a learned weight & gated-attention MIL on the fused vectors \\
CrossFusion\,\cite{soraki2026crossfusion} & cross-attention between the \magn{20} and \magn{5} sequences & convolutional fusion of the attended features \\
H$^2$-MIL\,\cite{hou2022hierarchical} & graph of patch and region nodes linked by containment & heterogeneous graph convolution and hierarchical pooling \\
DAS-MIL\,\cite{Bontempo2023_MICCAI} & graph of patch and region nodes & distillation between the two scales \\
MS-RGCN\,\cite{bazargani2024msrgcn} & graph with edge types within and across magnifications & relational graph convolution \\
KMG-Mamba\,\cite{duan2025kmgmamba} & multi-scale graph of patch and region nodes & knowledge-guided Mamba layers on the graph \\
\bottomrule
\end{tabular}
\caption{\textbf{Multi-scale baselines.} How each baseline of Table~\ref{tab:accuracy} combines the two magnifications.}
\label{tab:app-baselines}
\end{table}

\section{Additional Analysis}
\label{app:analysis}

\begin{figure*}[!t]
\centering
\includegraphics[width=\textwidth]{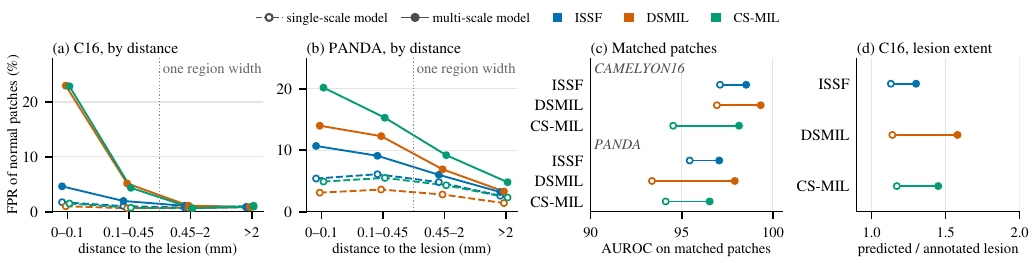}
\caption{\textbf{Patch measures not shown in Table~\ref{tab:patch}} (test, five-fold means). (a, b) Share of normal patches above the 99th percentile of the instance scores on the normal test slides, by distance to the lesion, on CAMELYON16 (a) and PANDA (b). (c) Matched AUROC: lesion patches in lesion regions against normal patches in lesion-free regions. (d) Ratio of predicted to annotated lesion patches, median over the 52 CAMELYON16 macrometastasis slides.}
\label{fig:app-patch}
\end{figure*}

\paragraph{Further details of Section~\ref{sec:analysis}.} Figure~\ref{fig:app-patch}a and b threshold the instance scores at the 99th percentile of those on the normal test slides. Figure~\ref{fig:app-patch}d gives the ratio of predicted to annotated lesion patches on the CAMELYON16 macrometastasis slides.

A slide prediction counts as positive when the predicted class is tumor on CAMELYON16 or ISUP grade 1--5 on PANDA.

When a patch or region is labeled lesion at 25\% or 75\% lesion area instead of half, the multi-scale minus single-scale mismatched AUROC of the methods of Table~\ref{tab:patch} on CAMELYON16 is $-74.4$ to $-1.2$ points at 25\% (93 slides with at least five patches of each kind), $-64.2$ to $-0.9$ at 75\% (19 slides) and $-69.9$ to $-1.1$ at 50\% (60 slides).

Figure~\ref{fig:app-patch}c gives the matched AUROC of the multi-scale and single-scale models. Table~\ref{tab:app-patchprobe} adds, for the graph models of Section~\ref{sec:region}, a probe trained on the mismatched patches alone.

\def\draftcolorname{black}

\paragraph{Basic remedies.}
\label{app:remedies}
Late fusion and the min rule combine the scores of the single-scale and region-only models per patch (Table~\ref{tab:app-rules}). Here $z_{20}$ and $z_5$ are the instance scores of the two models, standardized within each slide. For the FPR, the threshold is set per slide so that 1\% of the normal patches in its lesion-free regions exceed it. Table~\ref{tab:app-e2} tests three rules that limit where or how much the region adds: a hard gate $z_{20} + a\,\max(z_5, 0)\,\mathbb{1}[z_{20} > t]$, a smooth bound $p_{20} + \tanh(w z_5)\,p_{20}(1-p_{20})$ with $p_{20} = \sigma(z_{20})$, and a learned gate $z_{20} + a\,\sigma(4(z_{20} - t))\,z_5$.

\begin{table}[!t]
\centering
\footnotesize
\setlength{\tabcolsep}{1.1pt}
\begin{tabular}{@{}lrrrrrrrrr@{}}
\toprule
 & \multicolumn{4}{c}{\stk{FPR inside\\lesion regions (\%)}} & \stk{small\\lesions} & \multicolumn{2}{c}{\stk{isolated micro-\\metastases}} & \stk{late\\fusion} & \stk{BRACS\\BAcc} \\
\cmidrule(lr){2-5}\cmidrule(lr){6-6}\cmidrule(lr){7-8}\cmidrule(lr){9-9}\cmidrule(lr){10-10}
Method & single & multi & \stk{late\\fusion} & \stk{min\\rule} & \stk{min\\rule} & multi & \stk{min\\rule} & $a$ & multi \\
\midrule
ISSF    & 3.5 & 12.3 & 7.3  & 12.2 & $-4.0$ & $+4.1$  & $-9.8$  & 0.15 & $-0.4$ \\
DSMIL   & 2.6 & 75.3 & 75.7 & 14.4 & $-1.3$ & $-0.8$  & $-8.9$  & 1.05 & $+7.1$ \\
CS-MIL  & 2.1 & 77.3 & 77.5 & 8.6  & $-4.7$ & $0.0$   & $-17.1$ & 0.65 & $+3.1$ \\
DAS-MIL & 5.4 & 94.7 & 90.6 & 17.5 & $-4.9$ & $-4.1$  & $-19.5$ & 3.00 & $-1.0$ \\
\bottomrule
\end{tabular}
\caption{\textbf{Late fusion and the min rule} (CAMELYON16 except the BRACS column, test slides of the five folds pooled). The FPR columns are rates (\%), and the other columns except $a$ are changes against the single-scale model. Small lesions is the AUROC of lesion patches against normal patches of lesion-free regions, per slide and averaged over the 54 slides with lesion patches but no lesion region, and isolated micrometastases is the detection rate of the 123 isolated deposits. The region weight $a$ in $z_{20} + a\,z_{5}$ is chosen on the validation slides. BRACS is the change in slide BAcc on the 547 BRACS slides pooled over the five folds.}
\label{tab:app-rules}
\end{table}

\begin{table}[!t]
\centering
\footnotesize
\setlength{\tabcolsep}{2.5pt}
\begin{tabular}{@{}lccccc@{}}
\toprule
Rule & \stk{FPR inside\\lesion\\regions (\%)} & \stk{small\\lesions} & \stk{isolated\\micro-\\metastases (\%)} & \stk{matched\\AUROC} & \stk{slide\\BAcc} \\
\midrule
\multicolumn{6}{@{}l}{\textit{ISSF}} \\
\hspace{4pt}hard gate & 4.0 & 98.6 & 94.3 & 97.1 & 93.1 \\
\hspace{4pt}smooth bound & 11.5 & 98.5 & 94.3 & 98.1 & 93.8 \\
\hspace{4pt}learned gate & 3.5 & 98.6 & 93.5 & 97.1 & 93.1 \\
\multicolumn{6}{@{}l}{\textit{DSMIL}} \\
\hspace{4pt}hard gate & 3.2 & 99.1 & 95.9 & 97.0 & 91.6 \\
\hspace{4pt}smooth bound & 13.1 & 99.4 & 95.9 & 98.1 & 92.8 \\
\hspace{4pt}learned gate & 2.6 & 99.0 & 95.9 & 96.9 & 92.6 \\
\multicolumn{6}{@{}l}{\textit{CS-MIL}} \\
\hspace{4pt}hard gate & 2.1 & 97.8 & 96.7 & 94.6 & 93.5 \\
\hspace{4pt}smooth bound & 41.3 & 98.4 & 95.9 & 96.4 & 93.5 \\
\hspace{4pt}learned gate & 2.1 & 97.7 & 95.9 & 94.5 & 93.2 \\
\bottomrule
\end{tabular}
\caption{\textbf{Gated and bounded late fusion} (CAMELYON16, test slides of the five folds pooled; slide BAcc is the five-fold mean). Small lesions and isolated micrometastases are defined as in Table~\ref{tab:app-rules} and given as values. The rule parameters are chosen per fold on the validation slides. For slide BAcc, the rule is applied to the slide log-odds.}
\label{tab:app-e2}
\end{table}

\def\draftcolorname{black}
\paragraph{PANDA.}
Inside the PANDA regions that are at least half cancer, no patch is at least half benign epithelium in the Radboud masks. The median slide has one normal patch inside a lesion region. For the distance bands of Figure~\ref{fig:dilution}d and Figure~\ref{fig:app-patch}a, b, the distance of a normal patch to the nearest cancer patch is measured on the patch grid.

\def\draftcolorname{black}
\paragraph{Isolated tumor cells.}
The CAMELYON16 annotations contain 2853 components smaller than 0.2~mm. Of these, 2190 share a patch with another component and 2715 lie within 2~mm of a larger metastasis. Section~\ref{app:remedies} uses the 123 isolated micrometastases and the 54 slides with lesion patches but no lesion region.

\section{Further Remarks on the Method}
\label{app:method}
\paragraph{Consequences of Proposition~\ref{prop:open}.} On the probability scale, $\exp e_k(i)$ lies between $p^2$ and $(2 - p)\,p^2$, so the region raises it by a factor of at most $2 - p$. Both bounds use the per-dimension probabilities of Section~\ref{sec:prelim}. The limit $h(p) = \log(2 - p)$ falls from $\log 2$ at $p = 0$ to 0 at $p = 1$, and it is 0.64, 0.41 and 0.10 at $p = 0.1$, 0.5 and 0.9. The same inequalities hold for exact boxes with $p > 0$, and $B_i \subseteq C_k$ then gives $p = 1$ and $e_k(i) = 0$ for any $R_t$.

\paragraph{Pooling ranges.} The log-sum-exp (LSE) pooling $\bar e_k$\,\cite{pinheiro2015lse} lies between $\max_i e_k(i) - \tau_k \log N$ and $\max_i e_k(i)$, so it differs from the highest instance score by at most $\tau_k \log N$, which is less than $\log N$ because $\tau_k < 1$. As the temperature grows, LSE pooling moves toward the mean of the instance scores\,\cite{pinheiro2015lse}, and the Mean row of Table~\ref{tab:ablation} is this pooling at a fixed temperature of 1000. Raising every instance score by at most $\delta$ raises $\bar e_k$ by at most $\delta$. The region adds less than $\log 2$ to each instance score, so it raises $s_k$ of Eq.~\eqref{eq:pool} by less than $\operatorname{softplus}(g_k) \log 2$.

\section{Additional Results}
\label{app:results}

\begin{figure}[!t]
\centering
\includegraphics[width=\columnwidth]{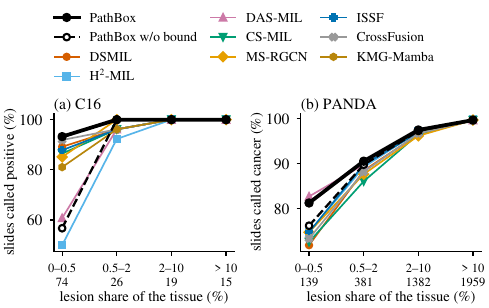}
\caption{\textbf{Slides called positive (CAMELYON16) or cancer (PANDA) by lesion share of the tissue} (test, five folds pooled; the number under each bin is its slide count). The black line is \method{}, the dashed line \method{} without the bound, and the colored lines are the multi-scale baselines of Table~\ref{tab:accuracy}.}
\label{fig:small-curves}
\end{figure}

\paragraph{Slides by lesion size.}
\label{app:small}
Figure~\ref{fig:small-curves} extends Figure~\ref{fig:small-lesion} to all lesion sizes. The lesion slides of the test folds (pooled) are binned by the share of the tissue that the annotated lesion covers.

\begin{table}[!t]
\centering
\footnotesize
\setlength{\tabcolsep}{4pt}
\begin{tabular}{@{}lcccc@{}}
\toprule
Input & BRACS & CAMELYON16 & PANDA & UCEC \\
\midrule
\multicolumn{5}{@{}l}{\textit{ABMIL\,\cite{ilse2018attention}}} \\
\magn{20} & 40.1 $\pm$ 5.3 & 94.5 $\pm$ 3.3 & 62.7 $\pm$ 1.3 & 77.1 $\pm$ 5.2 \\
\magn{5} & 45.2 $\pm$ 5.3 & 86.0 $\pm$ 3.7 & 56.0 $\pm$ 1.6 & 77.3 $\pm$ 6.1 \\
\multicolumn{5}{@{}l}{\textit{CLAM-SB\,\cite{lu2021clam}}} \\
\magn{20} & 39.7 $\pm$ 5.4 & 93.4 $\pm$ 3.3 & 62.9 $\pm$ 1.2 & 78.3 $\pm$ 3.6 \\
\magn{5} & 44.7 $\pm$ 3.2 & 85.5 $\pm$ 3.5 & 58.4 $\pm$ 1.8 & 77.0 $\pm$ 6.1 \\
\multicolumn{5}{@{}l}{\textit{TransMIL\,\cite{shao2021transmil}}} \\
\magn{20} & 39.6 $\pm$ 5.5 & 94.9 $\pm$ 3.1 & 61.2 $\pm$ 0.7 & 79.4 $\pm$ 6.6 \\
\magn{5} & 40.7 $\pm$ 5.9 & 86.3 $\pm$ 3.1 & 55.6 $\pm$ 1.8 & 74.8 $\pm$ 2.9 \\
\bottomrule
\end{tabular}
\caption{\textbf{Single-scale (\magn{20}) and region-only (\magn{5}) models} (BAcc, \%, test, five-fold mean $\pm$ SD, UCEC per patient), with the folds of Table~\ref{tab:accuracy}.}
\label{tab:app-single}
\end{table}

\begin{table}[!t]
\centering
\footnotesize
\setlength{\tabcolsep}{2.4pt}
\begin{tabular}{@{}l*{6}{c}@{}}
\toprule
 & \multicolumn{4}{c}{slide BAcc} & \multicolumn{2}{c}{CAMELYON16} \\
\cmidrule(lr){2-5}\cmidrule(l){6-7}
 & BRACS & C16 & PANDA & UCEC & small & FPR$\downarrow$ \\
\midrule
\multicolumn{7}{@{}l}{\textit{(a) Containment weight}} \\
\rowcolor{defrow}\hspace{3pt}\textbf{$\mu = 0.15$ (default)} & \textbf{43.8} & \textbf{96.0} & \textbf{63.4} & \textbf{79.1} & \textbf{90.9} & \textbf{3.3} \\
\hspace{3pt}$\mu = 0.05$ & 48.3 & \textcolor{gray!65}{93.7} & \textcolor{gray!65}{62.6} & \textcolor{gray!65}{78.6} & \textcolor{gray!65}{86.4} & 2.7 \\
\hspace{3pt}$\mu = 0.3$ & \textcolor{gray!65}{41.9} & \textcolor{gray!65}{93.7} & \textcolor{gray!65}{62.7} & 79.9 & \textcolor{gray!65}{86.4} & \textcolor{gray!65}{3.8} \\
\midrule
\multicolumn{7}{@{}l}{\textit{(b) Head width}} \\
\rowcolor{defrow}\hspace{3pt}\textbf{256 (default)} & \textbf{43.8} & \textbf{96.0} & \textbf{63.4} & \textbf{79.1} & \textbf{90.9} & \textbf{3.3} \\
\hspace{3pt}128 & \textcolor{gray!65}{41.0} & \textcolor{gray!65}{93.0} & 63.5 & \textcolor{gray!65}{78.6} & \textcolor{gray!65}{85.2} & 2.7 \\
\hspace{3pt}512 & 45.0 & \textcolor{gray!65}{93.9} & \textcolor{gray!65}{63.2} & \textcolor{gray!65}{78.6} & \textcolor{gray!65}{85.2} & \textcolor{gray!65}{3.8} \\
\midrule
\multicolumn{7}{@{}l}{\textit{(c) Box dimension}} \\
\rowcolor{defrow}\hspace{3pt}\textbf{$d = 32$ (default)} & \textbf{43.8} & \textbf{96.0} & \textbf{63.4} & \textbf{79.1} & \textbf{90.9} & \textbf{3.3} \\
\hspace{3pt}$d = 8$ & \textcolor{gray!65}{39.8} & \textcolor{gray!65}{94.4} & 63.4 & \textcolor{gray!65}{77.8} & \textcolor{gray!65}{84.1} & \textcolor{gray!65}{3.6} \\
\hspace{3pt}$d = 16$ & \textcolor{gray!65}{42.2} & \textcolor{gray!65}{94.7} & \textcolor{gray!65}{63.2} & \textcolor{gray!65}{78.9} & \textcolor{gray!65}{87.5} & \textcolor{gray!65}{3.7} \\
\hspace{3pt}$d = 64$ & \textcolor{gray!65}{42.4} & \textcolor{gray!65}{94.6} & 63.5 & 79.6 & \textcolor{gray!65}{86.4} & 3.0 \\
\midrule
\multicolumn{7}{@{}l}{\textit{(d) Gumbel scale}} \\
\rowcolor{defrow}\hspace{3pt}\textbf{$\beta = 0.1$ (default)} & \textbf{43.8} & \textbf{96.0} & \textbf{63.4} & \textbf{79.1} & \textbf{90.9} & \textbf{3.3} \\
\hspace{3pt}$\beta = 0.05$ & \textcolor{gray!65}{42.3} & \textcolor{gray!65}{93.2} & \textcolor{gray!65}{62.6} & 80.3 & \textcolor{gray!65}{79.5} & \textcolor{gray!65}{5.1} \\
\hspace{3pt}$\beta = 0.2$ & \textcolor{gray!65}{36.5} & \textcolor{gray!65}{84.8} & 63.8 & \textcolor{gray!65}{74.6} & \textcolor{gray!65}{54.5} & 2.7 \\
\bottomrule
\end{tabular}
\caption{\textbf{Sensitivity of \method{}} (test, five-fold means). One setting is changed at a time, with the code and protocol of Table~\ref{tab:ablation}. Columns as in Table~\ref{tab:ablation}. The default is shaded and bold, and gray marks a result worse than the default.}
\label{tab:app-sensitivity}
\end{table}

\begin{table}[!htbp]
\centering
\footnotesize
\setlength{\tabcolsep}{4pt}
\begin{tabular}{@{}llcccc@{}}
\toprule
 & & \multicolumn{2}{c}{CAMELYON16} & \multicolumn{2}{c}{PANDA} \\
\cmidrule(lr){3-4}\cmidrule(l){5-6}
Probe trained on & Model & $v_i$ & $x_i$ & $v_i$ & $x_i$ \\
\midrule
all patches & H$^2$-MIL & 84.2 & 97.9 & 53.8 & 98.6 \\
            & DAS-MIL   & 57.2 & 97.9 & 19.6 & 98.6 \\
            & MS-RGCN   & 94.7 & 97.9 & 35.1 & 98.6 \\
\midrule
mismatched  & H$^2$-MIL & 88.8 & 98.0 & 58.9 & 98.2 \\
patches     & DAS-MIL   & 75.5 & 98.0 & 78.0 & 98.2 \\
only        & MS-RGCN   & 98.7 & 98.0 & 86.5 & 98.2 \\
\bottomrule
\end{tabular}
\caption{\textbf{Patch probes of Section~\ref{sec:region}} (test, five-fold means). AUROC on mismatched test patches of a linear probe trained on all patches (as in Figure~\ref{fig:probe}) or on mismatched patches only. An AUROC of 0 means that the probe follows the region label.}
\label{tab:app-patchprobe}
\end{table}

\begin{table*}[!t]
\centering
\footnotesize
\setlength{\tabcolsep}{3.5pt}
\begin{tabular}{lllcccccc}
\toprule
 & & & & \multicolumn{3}{c}{Time per slide (ms)} & & \\
\cmidrule(lr){5-7}
Family & Method & Added cost & Param.\ (M) & all & small & large & ratio & Peak (MiB) \\
\midrule
fusion & DSMIL\,\cite{li2021dual} & $O(Nh)$ & 0.15 & 16.4 & 16.0 & 16.9 & 1.06 & 612 \\
 & CS-MIL\,\cite{deng2024crossscale} & $O(Nh)$ & 0.04 & 7.7 & 8.6 & 5.9 & 0.69 & 71 \\
 & ISSF\,\cite{yu2026enhancing} & $O(Nh)$ & 1.05 & 8.1 & 7.0 & 20.2 & 2.86 & 1{,}137 \\
 & CrossFusion\,\cite{soraki2026crossfusion} & $O(NMh)$ & 21.39 & 48.2 & 30.3 & 104.5 & 3.45 & 765 \\
\midrule
graph & H$^2$-MIL\,\cite{hou2022hierarchical} & $O(L(N + M)h^2 + LcNh + M^2)$ & 0.37 & 924.4 & 835.5 & 971.3 & 1.16 & 5{,}780 \\
 & DAS-MIL\,\cite{Bontempo2023_MICCAI} & $O(L(N + M)h^2 + LcNh)$ & 2.31 & 109.2 & 78.3 & 182.1 & 2.33 & 17{,}953 \\
 & MS-RGCN\,\cite{bazargani2024msrgcn} & $O(L(N + M)h^2 + LcNh)$ & 2.59 & 224.2 & 215.8 & 270.2 & 1.25 & 3{,}944 \\
 & KMG-Mamba\,\cite{duan2025kmgmamba} & $O(N^2h)$ & 2.18 & 105.2 & 76.2 & 372.7 & 4.89 & 2{,}636 \\
\midrule
 & \method{} & $O(NKd)$ & 0.50 & 8.9 & 8.7 & 15.9 & 1.82 & 677 \\
\bottomrule
\end{tabular}
\caption{\textbf{Cost of one slide prediction.} Added cost is the forward cost beyond $O((N + M)Fh)$. Parameters exclude CONCH. Time is the median forward time per CAMELYON16 test slide, over all slides and over the 25\% of slides with the smallest and the largest $N$. Ratio is the large time over the small time. Peak is the largest GPU memory during one slide.}
\label{tab:app-cost}
\end{table*}

\begin{table*}[!t]
\centering
\footnotesize
\setlength{\tabcolsep}{3.5pt}
\begin{tabular}{@{}l*{12}{c}@{}}
\toprule
 & \multicolumn{3}{c}{BRACS} & \multicolumn{3}{c}{CAMELYON16} & \multicolumn{3}{c}{PANDA} & \multicolumn{3}{c}{UCEC} \\
\cmidrule(lr){2-4}\cmidrule(lr){5-7}\cmidrule(lr){8-10}\cmidrule(l){11-13}
Method & BAcc & AUROC & F1 & BAcc & AUROC & F1 & BAcc & AUROC & F1 & BAcc & AUROC & F1 \\
\midrule
\multicolumn{13}{@{}l}{\textit{PLIP}} \\
DSMIL & \textcolor{gray!65}{35.8} & \textbf{80.9} & \textcolor{gray!65}{32.8} & \textcolor{gray!65}{82.5} & \textcolor{gray!65}{89.7} & \textcolor{gray!65}{82.9} & \textcolor{gray!65}{55.4} & \textcolor{gray!65}{88.7} & \textcolor{gray!65}{55.1} & \textcolor{gray!65}{59.3} & \textcolor{gray!65}{77.3} & \textcolor{gray!65}{60.5} \\
CS-MIL & \textcolor{gray!65}{27.2} & \textcolor{gray!65}{76.2} & \textcolor{gray!65}{22.1} & \textcolor{gray!65}{79.5} & \textcolor{gray!65}{86.6} & \textcolor{gray!65}{77.2} & \textcolor{gray!65}{55.2} & \textcolor{gray!65}{89.2} & \textcolor{gray!65}{54.9} & \textcolor{gray!65}{53.6} & \textcolor{gray!65}{73.6} & \textcolor{gray!65}{51.5} \\
ISSF & \textcolor{gray!65}{27.4} & \textcolor{gray!65}{74.9} & \textcolor{gray!65}{23.2} & \textbf{88.9} & \textbf{95.6} & \textbf{89.2} & \textcolor{gray!65}{55.6} & \textcolor{gray!65}{89.1} & \textcolor{gray!65}{55.4} & \textcolor{gray!65}{61.1} & \textcolor{gray!65}{77.0} & \textcolor{gray!65}{60.5} \\
CrossFusion & \textcolor{gray!65}{27.7} & \textcolor{gray!65}{77.7} & \textcolor{gray!65}{23.8} & \textcolor{gray!65}{65.4} & \textcolor{gray!65}{77.7} & \textcolor{gray!65}{61.4} & \textcolor{gray!65}{56.7} & \textcolor{gray!65}{89.5} & \textcolor{gray!65}{56.7} & \textcolor{gray!65}{63.4} & \textcolor{gray!65}{76.5} & \textcolor{gray!65}{62.5} \\
H$^2$-MIL & \textcolor{gray!65}{32.4} & \textcolor{gray!65}{75.3} & \textcolor{gray!65}{29.4} & \textcolor{gray!65}{57.0} & \textcolor{gray!65}{60.4} & \textcolor{gray!65}{56.2} & \textcolor{gray!65}{56.6} & \textcolor{gray!65}{88.9} & \textcolor{gray!65}{56.9} & \textcolor{gray!65}{52.1} & \textcolor{gray!65}{67.8} & \textcolor{gray!65}{49.4} \\
DAS-MIL & \textcolor{gray!65}{28.7} & \textcolor{gray!65}{75.0} & \textcolor{gray!65}{24.4} & \textbf{90.2} & \textbf{94.6} & \textbf{90.8} & \textcolor{gray!65}{54.8} & \textcolor{gray!65}{88.8} & \textcolor{gray!65}{54.7} & \textcolor{gray!65}{50.5} & \textcolor{gray!65}{66.7} & \textcolor{gray!65}{45.3} \\
MS-RGCN & \textbf{38.8} & \textbf{81.4} & \textbf{35.2} & \textcolor{gray!65}{77.9} & \textcolor{gray!65}{84.6} & \textcolor{gray!65}{78.3} & \textcolor{gray!65}{56.3} & \textcolor{gray!65}{89.4} & \textcolor{gray!65}{56.8} & \textcolor{gray!65}{64.6} & \textbf{78.8} & \textcolor{gray!65}{65.7} \\
KMG-Mamba & \textcolor{gray!65}{28.9} & \textcolor{gray!65}{75.1} & \textcolor{gray!65}{25.0} & \textcolor{gray!65}{82.7} & \textcolor{gray!65}{88.0} & \textcolor{gray!65}{82.5} & \textcolor{gray!65}{57.1} & \textcolor{gray!65}{89.4} & \textcolor{gray!65}{57.2} & \textcolor{gray!65}{62.8} & \textcolor{gray!65}{78.4} & \textcolor{gray!65}{63.8} \\
\rowcolor{defrow}\method{} & 37.8 & 78.6 & 34.1 & 86.7 & 93.3 & 87.3 & \textbf{57.9} & \textbf{90.1} & \textbf{57.5} & \textbf{67.8} & \textbf{78.8} & \textbf{68.4} \\
\midrule
\multicolumn{13}{@{}l}{\textit{Phikon}} \\
DSMIL & \textcolor{gray!65}{38.4} & \textcolor{gray!65}{80.2} & \textcolor{gray!65}{33.9} & \textcolor{gray!65}{95.5} & \textcolor{gray!65}{97.5} & \textcolor{gray!65}{95.8} & \textcolor{gray!65}{63.2} & \textcolor{gray!65}{91.8} & \textcolor{gray!65}{63.2} & \textbf{79.4} & \textbf{90.3} & \textbf{81.1} \\
CS-MIL & \textcolor{gray!65}{31.5} & \textcolor{gray!65}{78.9} & \textcolor{gray!65}{25.7} & \textcolor{gray!65}{76.0} & \textcolor{gray!65}{80.5} & \textcolor{gray!65}{74.5} & \textcolor{gray!65}{65.0} & \textcolor{gray!65}{93.0} & \textcolor{gray!65}{65.3} & \textcolor{gray!65}{71.7} & \textcolor{gray!65}{87.9} & \textcolor{gray!65}{72.2} \\
ISSF & \textcolor{gray!65}{42.7} & \textcolor{gray!65}{82.0} & \textcolor{gray!65}{40.6} & \textcolor{gray!65}{95.7} & \textcolor{gray!65}{98.2} & \textcolor{gray!65}{96.0} & \textcolor{gray!65}{62.8} & \textcolor{gray!65}{92.6} & \textcolor{gray!65}{62.5} & \textcolor{gray!65}{77.7} & \textcolor{gray!65}{88.2} & \textcolor{gray!65}{77.0} \\
CrossFusion & \textcolor{gray!65}{33.9} & \textcolor{gray!65}{79.7} & \textcolor{gray!65}{28.1} & \textcolor{gray!65}{68.4} & \textcolor{gray!65}{76.0} & \textcolor{gray!65}{63.1} & \textcolor{gray!65}{62.4} & \textcolor{gray!65}{92.3} & \textcolor{gray!65}{62.4} & \textbf{78.2} & \textcolor{gray!65}{88.4} & \textcolor{gray!65}{77.9} \\
H$^2$-MIL & \textcolor{gray!65}{33.0} & \textcolor{gray!65}{74.9} & \textcolor{gray!65}{31.3} & \textcolor{gray!65}{63.8} & \textcolor{gray!65}{68.4} & \textcolor{gray!65}{63.4} & \textbf{67.1} & 93.4 & \textbf{67.8} & \textcolor{gray!65}{63.1} & \textcolor{gray!65}{78.8} & \textcolor{gray!65}{64.8} \\
DAS-MIL & \textcolor{gray!65}{30.4} & \textcolor{gray!65}{77.2} & \textcolor{gray!65}{26.6} & \textcolor{gray!65}{95.3} & \textcolor{gray!65}{98.2} & \textcolor{gray!65}{95.3} & \textcolor{gray!65}{66.4} & \textcolor{gray!65}{93.2} & \textcolor{gray!65}{66.6} & \textcolor{gray!65}{75.4} & \textcolor{gray!65}{87.7} & \textcolor{gray!65}{75.4} \\
MS-RGCN & \textcolor{gray!65}{43.1} & \textbf{84.0} & \textcolor{gray!65}{40.5} & \textcolor{gray!65}{93.1} & \textcolor{gray!65}{96.0} & \textcolor{gray!65}{93.6} & \textcolor{gray!65}{64.4} & \textcolor{gray!65}{92.8} & \textcolor{gray!65}{64.6} & \textbf{78.6} & \textbf{90.2} & \textcolor{gray!65}{77.8} \\
KMG-Mamba & \textcolor{gray!65}{41.6} & \textcolor{gray!65}{82.6} & \textcolor{gray!65}{38.9} & \textcolor{gray!65}{95.9} & \textcolor{gray!65}{98.4} & \textcolor{gray!65}{96.1} & \textcolor{gray!65}{66.1} & \textbf{93.5} & \textcolor{gray!65}{66.5} & \textcolor{gray!65}{74.0} & \textcolor{gray!65}{86.6} & \textcolor{gray!65}{74.8} \\
\rowcolor{defrow}\method{} & \textbf{47.0} & 83.8 & \textbf{43.8} & \textbf{96.4} & \textbf{99.1} & \textbf{96.6} & 66.6 & 93.4 & 66.9 & 78.1 & 88.6 & 78.3 \\
\bottomrule
\end{tabular}
\caption{\textbf{Other tile encoders} (test, five-fold means, \%, UCEC per patient), with the models, folds and settings of Table~\ref{tab:accuracy}. Within each encoder, bold marks the best result and baselines above \method{}, gray those below \method{}.}
\label{tab:app-encoders}
\end{table*}

\section{General Form of Preservation}
\label{app:general}
Section~\ref{sec:bg-preserve} states preservation for any instance score. For a point embedding, property (a) cannot be stated directly, because a point embedding does not separate the part of the patch shared with the region. When the patch, its region and each class are sets in one feature space, with patch box $B_i$, region box $R_t$ and class box $C_k$, let $p_k(i) = \pi(C_k \mid B_i)$. The shared part is then described by $\alpha = \pi(R_t \mid B_i)$ and $q = \pi(C_k \cap R_t \mid B_i)$. Property (a) requires that the score depend on the region only through $\alpha$ and $q$ and not decrease as $q$ grows at fixed $p$ and $\alpha$. The score at $\alpha = q = 0$ is $u^0_k(i)$. Definition~\ref{def:preserve-general} states this for any sets with conditional probabilities, as in the controls of Table~\ref{tab:ablation}.
\begin{definition}[Preservation, general form]\label{def:preserve-general}
Let $B_i$, $R_t$ and $C_k$ be the sets that represent patch $i$, its region $t$ and class $k$ in one feature space, and let $\pi(U \mid B_i) \in [0, 1]$ be a conditional probability of a set $U$ given $B_i$, or an increasing function of one, with $\pi(U \cap V \mid B_i) \le \min\{\pi(U \mid B_i), \pi(V \mid B_i)\}$. Write $p = \pi(C_k \mid B_i)$, $\alpha = \pi(R_t \mid B_i)$ and $q = \pi(C_k \cap R_t \mid B_i)$, so $q \le \min(p, \alpha)$. Let $u_k(i)$ be an instance score and $u^0_k(i)$ the same formula evaluated at $\alpha = q = 0$. The instance score satisfies preservation if, for every class $k$ and every region set $R_t$,
\textit{(a)} it depends on the region only through $\alpha$ and $q$, and at fixed $p$ and $\alpha$ it does not decrease as $q$ increases, and
\textit{(b)} $|u_k(i) - u^0_k(i)| \le h(p)$ for all such sets, where $h$ is non-increasing, $h(0) < \infty$ and $h(p) \to 0$ as $p \to 1$.
\end{definition}
Late fusion adds the instance scores of a single-scale model and a region-only model, and the min rule keeps the smaller of the two. Neither represents the patch or the region as a set. For them, we take $u^0_k(i)$ as the instance score of the single-scale model and $p$ as its probability of class $k$ (Section~\ref{sec:res-remedies}). With $z_{20}$ and $z_5$ the instance scores of the single-scale and region-only models, late fusion gives $u_k(i) - u^0_k(i) = a\,z_5$ and the min rule gives $-\max(0, z_{20} - z_5)$. For every $p$, both differences are unbounded in $z_5$ ($a\,z_5$ as $|z_5|$ grows, $-\max(0, z_{20} - z_5)$ as $z_5 \to -\infty$), so neither rule satisfies (b). For the conditional probability given the intersection (Remark~\ref{rem:share}), $u^0_k(i) = \log \pi(C_k \mid B_i)$.
For Gumbel boxes, every conditional probability lies in $(0, 1)$, because every side length of Eq.~\eqref{eq:vol} is positive and $U \cap V$ has a higher lower corner and a lower upper corner than $V$ in every dimension.

\section{Notes to Tables and Figures}
\label{app:notes}

\paragraph{Table~\ref{tab:ablation}.} With $p$, $\alpha$ and $q$ of Section~\ref{sec:evidence}, the variants use these instance scores: $\log[p + (1-p)\,\alpha q]$ without the cap, $\log p + \log[p + \alpha q]$ without $(1-p)$, $\log p + \log(\alpha q)$ for the product, $\log \pi(C_k \mid B_i \cap R_t)$ without the bound, and $\log p + \log[p + (1-p)\,q]$ without $\alpha_i$. The \magn{20}-only row is the single-scale \method{} of Section~\ref{app:settings}. With the region in the patch head, $f_{20}$ takes $[x_i, z_t]$ as input. The shuffled row evaluates the trained model with the region features permuted among the regions of the same slide. Without containment, training drops the containment term of Eq.~\eqref{eq:loss}. LSE with fixed $\tau_k$ keeps $\tau_k$ at its starting value of 0.5, mean pooling is LSE at a fixed temperature of 1000 (Section~\ref{app:method}), and attention replaces LSE pooling with gated attention\,\cite{ilse2018attention} over the instance scores. In (c), the point embedding uses one vector per patch, the sum of the \magn{20} encoding and the projected \magn{5} feature, read by a linear head with a log-sigmoid per class. The bounded point embedding computes $p$ with a sigmoid head on the \magn{20} encoding and $c_k$ with a $\tanh$ head on both encodings, and uses the score $\log[p + c_k\,p(1-p)]$. The Gaussian embedding turns each box into a diagonal Gaussian with standard deviation equal to the half width over $\sqrt{3}$. In the Gaussian membership row, the \magn{20} patch is a density, and the \magn{5} region and the class are memberships bounded by 1. These bounds give $q \le \min(p, \alpha)$, so the inequalities of Proposition~\ref{prop:open} hold. In the Gaussian overlap row, the normalized overlaps keep $q \le \alpha$ but not $q \le p$. The FPR follows Section~\ref{sec:analysis}, at the per-slide threshold on the 29 CAMELYON16 slides of Table~\ref{tab:patch}.

\paragraph{Section~\ref{sec:analysis} and Figure~\ref{fig:dilution}.} Mismatched and matched AUROC use the slides of Table~\ref{tab:patch}. The FPR uses the 29 CAMELYON16 test slides with at least 20 normal patches inside lesion regions and 100 in lesion-free regions. The mismatched AUROC, the FPR and the stroma AUROC of Table~\ref{tab:patch} are tested with a paired bootstrap over slides (2000 draws, 5\% level), and the multi-scale minus single-scale difference is significant for every method. Isolated micrometastases are the 123 deposits of 0.2--2~mm that share no patch with another deposit and lie more than 2~mm from a macrometastasis. A deposit counts as detected when its highest instance score exceeds the 99th percentile of the normal patches of the same slide that lie more than 2~mm from the annotation.

\section{Computational Cost}
\label{app:cost}

Table~\ref{tab:app-cost} and Figure~\ref{fig:cost} (Section~\ref{sec:res-time}) give the cost of one slide prediction for \method{} and the eight baselines of Table~\ref{tab:accuracy}. A slide has $N$ patches and $M \le N$ regions with at most 16 patches each, and the features have $F = 512$ dimensions. For a model, $h$ is the hidden width, $L$ the number of graph layers and $c \le 16$ the number of graph neighbors of a patch. The box dimension of \method{} is $d = 32$, and $K$ is the number of classes. Every model first maps the features to its hidden width at cost $O((N + M)Fh)$. The frozen CONCH encoder is not counted.

\section{Other Encoders}
\label{app:encoders}

Table~\ref{tab:app-encoders} repeats Table~\ref{tab:accuracy} with PLIP\,\cite{huang2023plip} (512 dimensions) and Phikon\,\cite{filiot2023phikon} (ViT-B/16, 768 dimensions) features of the same tiles.
\end{document}